\documentclass[10pt,twocolumn,letterpaper]{article}

\usepackage[pagenumbers]{cvpr}

\newcommand{\method}{CodecMem\xspace}
\newcommand{\ours}{\method(Ours)}

\usepackage{colortbl}
\usepackage{tikz}
\usepackage{arydshln}
\usepackage{multirow}
\definecolor{rankfirst}{HTML}{A6D8C0}
\definecolor{ranksecond}{HTML}{D4EBC3}
\definecolor{rankthird}{HTML}{FBF3BF}
\definecolor{bandgray}{gray}{0.92}
\newcommand{\first}[1]{\cellcolor{rankfirst}\textbf{#1}}
\newcommand{\second}[1]{\cellcolor{ranksecond}#1}
\newcommand{\third}[1]{\cellcolor{rankthird}#1}
\newcommand{\band}[2]{\multicolumn{#1}{>{\columncolor{bandgray}}l}{\textit{#2}} \\}

\usepackage{algorithm}
\usepackage{algpseudocode}

\definecolor{cvprblue}{rgb}{0.21,0.49,0.74}
\usepackage[breaklinks,colorlinks,allcolors=cvprblue]{hyperref}

\def\confName{CVPR}
\def\confYear{2027}

\title{Fast and Adaptive Visual Memory for Video and World Models}

\newcommand\authornote[1]{{\renewcommand\thefootnote{\fnsymbol{footnote}}\footnotetext[2]{#1}}}
\pretocmd\abstract{\authornote{Work done while at NVIDIA.}}{}{\PackageError{archive}{cannot patch \string\abstract}{}}

\author{%
Liyuan Zhu\textsuperscript{1,2,\dag}\quad Chao Liu\textsuperscript{1}\quad Julius Berner\textsuperscript{1}\quad
Tao Sun\textsuperscript{2}\quad Ying Shen\textsuperscript{1,3,\dag}\quad Shengyu Huang\textsuperscript{1}\\
Tianye Li\textsuperscript{1}\quad Amrita Mazumdar\textsuperscript{1}\quad Rafa{\l} Karp\textsuperscript{1}\quad
Enting Liu\textsuperscript{1}\quad Haithem Turki\textsuperscript{1}\\
Gordon Wetzstein\textsuperscript{2}\quad Iro Armeni\textsuperscript{2}\quad Shalini De Mello\textsuperscript{1}\quad
Alex Trevithick\textsuperscript{1}\\[6pt]
\textsuperscript{1}NVIDIA\qquad\textsuperscript{2}Stanford University\qquad\textsuperscript{3}UIUC\\[3pt]
\normalsize Project page: \href{https://research.nvidia.com/labs/amri/projects/codecmem/}{research.nvidia.com/labs/amri/projects/codecmem}}

\begin{document}
\twocolumn[{%
\renewcommand\twocolumn[1][]{#1}%
\maketitle
\begin{center}
  \centering
  \includegraphics[width=\textwidth]{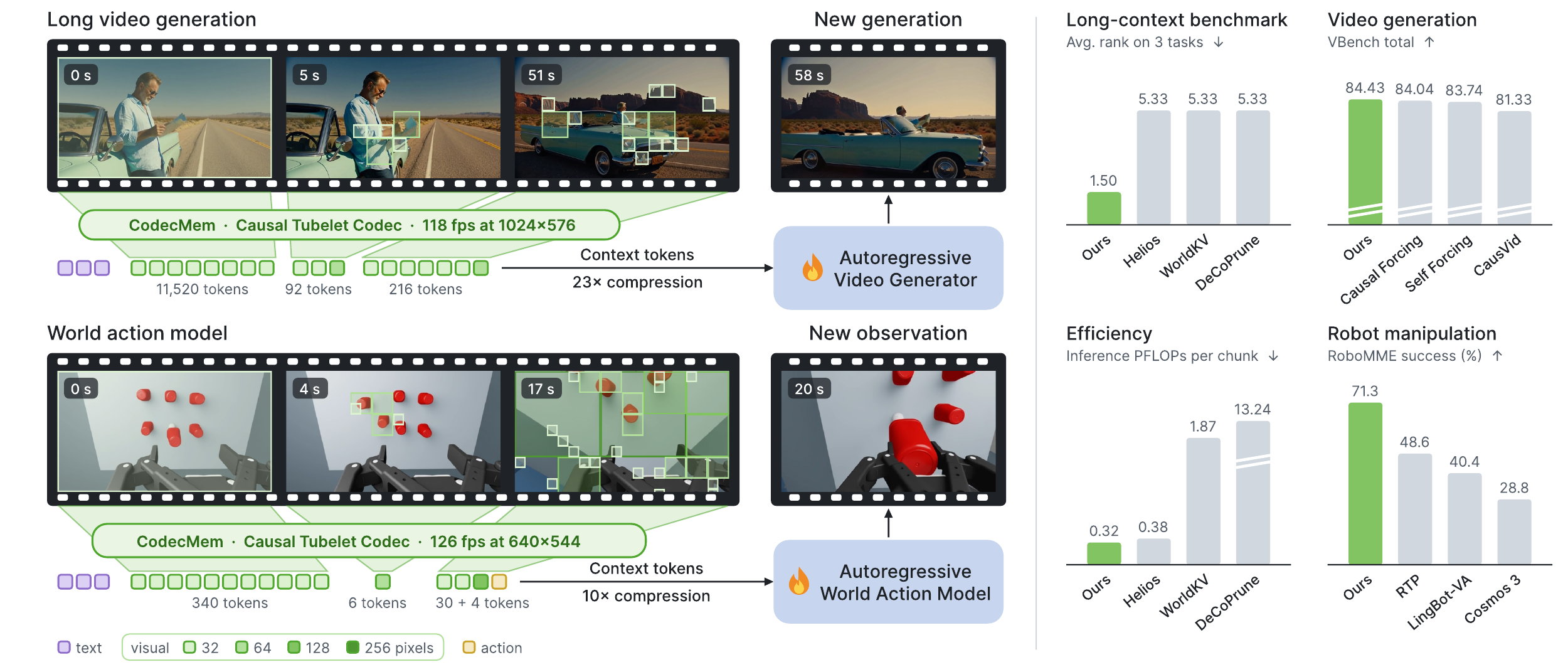}
  \captionof{figure}{\textbf{\method stores the memory of a video or world action model as an adaptive set of motion-compensated tubelets.} \emph{Left:} the tubelet codec adaptively turns past context into codec tokens, and an autoregressive video model reads them to generate the next video chunk or act in a world action model. \emph{Right:} average rank of \method and strongest baselines on our long-context benchmark across retrieval, tracking and reconstruction along with inference FLOPs (\cref{tab:main}), VBench total (\cref{tab:vbench_compare}), and RoboMME success (\cref{tab:robomme}).}
  \label{fig:teaser}
\end{center}

}]
\begin{abstract}
We present \method, a fast (100+\,fps) and adaptive codec for long-context video and world models.
We introduce the first motion-compensated tubelet codec designed for generative video models: to encode an observation, it warps its own reconstruction of the previous frame with estimated flow and stores additional multi-scale tubelets only where this warping fails.
We condition video models on this codec memory, which spans the whole history, in place of dense attention over every token of every past frame.
On our benchmark that jointly tests retrieval, tracking, and spatial memory with up to 60\,s of context, \method ranks first among 12 compressed-memory baselines with 18$\times$ fewer inference FLOPs than dense attention, surpassing it on tracking beyond the training length.
It also learns the best long-context policy among world action models (WAMs) on RoboMME, enables in-context learning over multiple trials, and preserves subject consistency better than dense attention in long video generation at lower cost.
\end{abstract}

\section{Introduction}
\label{sec:intro}
The human eye compresses an immense stream of visual information before the brain even begins to reason about it~\cite{zheng2025unbearable}.
Prevailing theories attribute this real-time compression to neural mechanisms that exploit spatial and temporal correlations to suppress redundant information~\cite{srinivasan1982predictive}. We argue that video and world models should do the same: rather than repeatedly processing redundant visual observations, they should consolidate them into one complete visual memory that keeps only what it cannot predict from previously seen context.

Such memory is essential for long-horizon visual reasoning and generation. A generalist robot must remember the location of an object that leaves its field of view~\cite{dai2026robomme,cherepanov2025mikasa,torne2026mem}; a generated film must preserve characters and environments across minutes rather than seconds~\cite{he2026entitybench,wu2025moviebench,openai2024sora}; and a world simulator must propagate the consequences of physical interactions far beyond its next few frames~\cite{zhang2026mbench,deepmind2025genie3}.
Yet visual observation accumulates even when nothing changes.

Dense attention over one minute requires 334\,GiB of KV cache in a 33B video model~\cite{minimax2026h3}, and every new frame makes each denoising step slower. However, a model may not simply forget, as it cannot know which frames it will need later.
Enabling these applications therefore poses a significant challenge, as an effective visual memory must satisfy three requirements: it must be \textit{fast}, supporting inexpensive reads at every step of a rollout or control loop; \textit{adaptive}, allocating only as much capacity as the incoming information demands; and \textit{complete}, allowing attention to span the entire history at once.

Today's long video generators and world action models (WAMs)~\cite{li2026lingbotva,yuan2026fastwam} fail to satisfy all three. Dense attention~\cite{vaswani2017attention} attends to every token of every past frame, performing well, but its cost grows with every frame, whatever its content, so it is neither fast nor adaptive. Most methods truncate or compress the history to a fixed size~\cite{huang2025selfforcing,yin2025causvid,yang2026longlive,liu2026rolling,cui2026self,yuan2026helios,chandratreya2026millivid,wu2025pack,yi2026deep,guo2026dummy,chen2026pafu,luo2026future,shi2026surprise,zhu2026sanawm,savov2025statespacediffuser,po2025long,yu2025videossm,dalal2025minute,zhang2026test}, so they are neither adaptive nor complete. Likewise, retrieval methods~\cite{xiao2025worldmem,yu2025context,li2025vmem,huang2025memory,hu2026longliverag,yu2026memlearner} store all past history and the model attends only to the few frames or tokens they retrieve for each new generation, so their memory mechanism is also neither adaptive nor complete. In short, none is fast, adaptive, and complete at once.

To address these limitations, we look to traditional video compression techniques which replicate the frugality of human vision. Codecs such as H.264~\cite{wiegand2003h264}, which encode much of the video we watch, describe most frames by a motion field that warps previously reconstructed frames, plus a residual where the warp fails; like the human visual system, they only spend bits on what they cannot predict from history. They run in real time, their allocation adapts to video complexity, and their output fully parametrizes the complete visual context. A codec, however, produces a bitstream that  must be decoded before use. Video models instead need tokens they can attend to directly, built online and often from their own generations.

We show how to bridge this gap with \textbf{\method}, a long-context visual memory for video and world models, introducing a motion-compensated tubelet codec designed for generative video models. Our codec outputs multi-scale tubelets~\cite{arnab2021vivit}, the space-time blocks that video transformers embed as tokens. Unlike flow and residuals, most video generative models can natively understand these tubelets because each one corresponds to a region of the VAE latents over which they already operate.

As frames arrive, whether observed or generated, the codec warps its own reconstruction of the previous frame with optical flow, and augments the memory with tubelets only where the warped frame fails to match the new one, such as newly revealed content or complex motion. Static content thus costs few or no tokens. The video model attends to the complete codec memory at once, lowering the compute requirements of long-context video model training and inference by more than an order of magnitude compared to dense attention (\cref{tab:main}).

Our contributions are as follows:
\begin{enumerate}
  \item We construct the first fast, adaptive, and complete visual memory for long-context video and world models.
  \item We introduce a novel \emph{motion-compensated tubelet codec} and show how to condition a causal video model on its output as an adaptive \emph{codec memory}.

 \item We build a long-context benchmark that tests retrieval, tracking, and spatial memory together, with up to 60\,s of context, and implement $12$ memory baselines on one video backbone~\cite{wan2025} with the same training data and memory budget. Each of them falls far behind dense attention on at least one task.

\item On this benchmark, \method ranks first above the $12$ baselines and approaches dense attention at 18$\times$ fewer inference FLOPs, surpassing it on tracking beyond the training length (\cref{tab:main}). It also outperforms state-of-the-art WAMs on RoboMME~\cite{dai2026robomme} (\cref{tab:robomme}), matches dense attention at in-context learning (\cref{fig:push}), and preserves subject consistency better than dense attention in long video generation (\cref{fig:t2v_long}).
\end{enumerate}

\section{Related Work}
\label{sec:related}
\begin{figure*}[t]
  \centering
  \includegraphics[width=\linewidth]{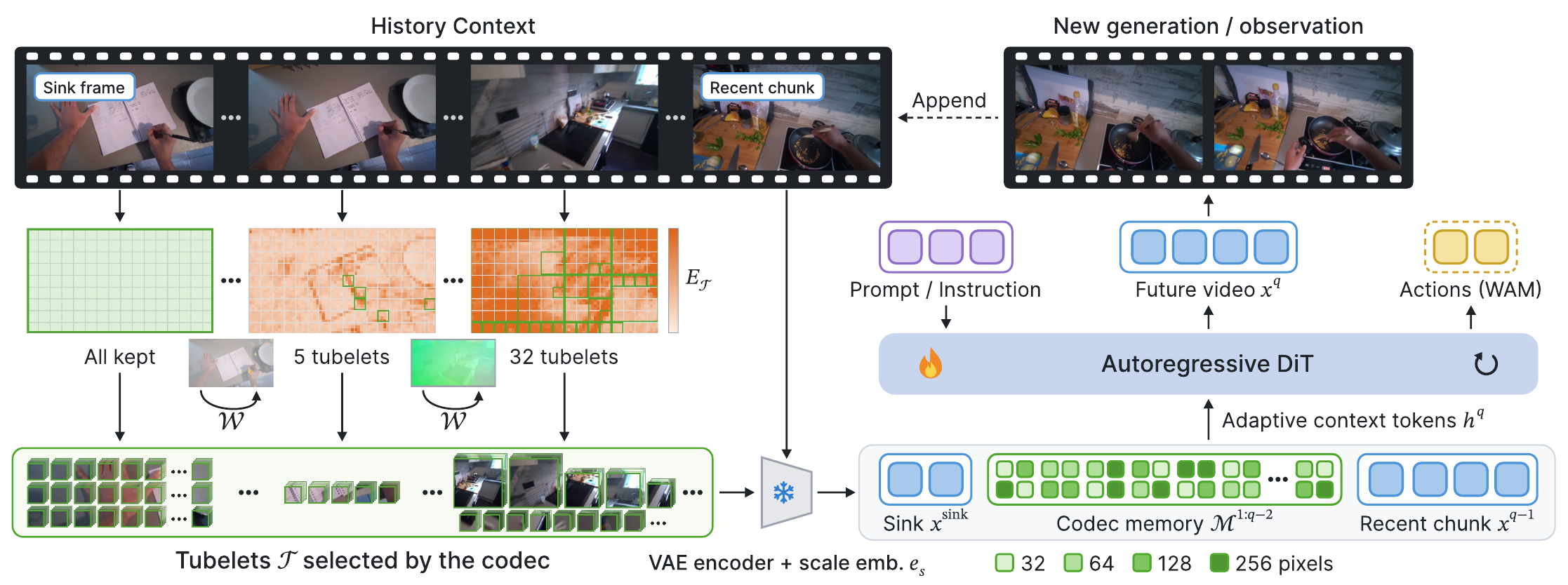}
  \caption{\textbf{\method overview} The codec keeps the full sink frame, predicts each later window by warping its previous reconstruction, and selects tubelets (green boxes) where the prediction error $E_\emptyset$ (orange) is large, so their number follows the content. The frozen VAE encodes the video; the latents of the selected tubelets are cropped and pooled to one size, and a scale embedding marks their scale. The DiT reads the sink, this codec memory and the recent chunk with the prompt, and generates the next chunk (and actions, in a WAM).}
  \label{fig:method}
\end{figure*}

\paragraph{Long-context video generation and WAM.}
Autoregressive video diffusion generates long videos iteratively, conditioning each new chunk on earlier generated ones~\cite{ruhe2024rolling,chen2024diffusionforcing,song2025history,henschel2025streamingt2v,gu2025long,sandai2025magi,chen2025skyreels,kodaira2026streamdit}.
Causal generators with a KV cache~\cite{yin2025causvid,huang2025selfforcing,lu2026reward} now generate minute-long videos~\cite{cui2026self,liu2026rolling,yang2026longlive,yesiltepe2026infinity,cai2026mode}, and a line of work reduces the drift that accumulates over such rollouts~\cite{guo2025_resampling_forcing,po2026bagger,li2026stable}.
Many of these limit the cache with a sliding window and attention sinks~\cite{xiao2024streamingllm,yang2026longlive,yi2026deep}, forgetting everything older; others select relevant past frames~\cite{xiao2025worldmem,yu2025context,li2025vmem,huang2025memory,ji2025memflow,zhang2025storymem,hu2026longliverag,cai2026mixture}, keep a 3D point map of the static scene~\cite{wu2025spmem}, or compress the history into a recurrent state~\cite{po2025long,savov2025statespacediffuser,yu2025videossm}, whose update rule can itself be a gradient step on the history at test time~\cite{dalal2025minute,zhang2026test}.
WAMs build robot policies on such video generators~\cite{li2026lingbotva,yuan2026fastwam,liu2026rtp,nvidia2026cosmos3}.
Their memory holds past observations rather than their own generations~\cite{li2026lingbotva}, but it is short, at times only the current observation~\cite{nvidia2026cosmos3}, and current WAMs struggle on memory-dependent benchmarks such as RoboMME~\cite{dai2026robomme,liu2026rtp}.
In both settings, keeping a dense KV cache of the full past is expensive: it grows linearly with the history, and every new chunk attends to all of it.
Instead of attending to this dense history more cheaply or summarizing it in a learned state, we tokenize it adaptively: tokens are spent only where hard to predict, so the memory spans the whole history at a fraction of the tokens.

\paragraph{Efficient video diffusion.}
Efficient attention lowers the training and inference cost of long token sequences in video diffusion transformers, through IO-aware or quantized kernels~\cite{dao2022flashattention,dao2024flashattention,zhang2025sageattention,zhang2025sageattention2} and sparse attention with fixed local patterns~\cite{zhang2025fast,li2025radial} or with masks estimated online or learned~\cite{xi2025sparse,yang2025sparse,xia2025training,zhang2025training,zhang2025spargeattention,zhang2026spargeattention2,zhang2026sla2,zhang2025vsa,wu2026vmoba,zhan2025bidirectional,jia2026moga}.
For autoregressive generation, sparse attention over past chunks~\cite{lv2026light,cai2026mixture} cuts the compute of attending to the history, but every past token stays in the cache.
Linear and hybrid linear attention~\cite{chen2026sana,zhu2026sanawm}, including the concurrent Video DeltaNet~\cite{xi2026videodeltanet}, instead bound the memory with a fixed-size state, into which all past frames are blended.
Our codec memory takes an orthogonal route: it removes redundancy from the tokenization of the history, so the KV cache shrinks but keeps the entire history under dense attention.

\paragraph{Visual token reduction.}
Both video understanding and video generation reduce visual tokens to scale to long videos.
For understanding, models prune redundant tokens~\cite{bolya2023token,lee2024video,tang2026onevision} or learn a neural patch selector to keep important content~\cite{shi2026autogaze,yang2026magevl}; closest to our codec view, codec-based models encode I-frames in full and use codec motion vectors and residuals to select or encode the other frames~\cite{sarkar2026cope,hou2026adacodec,jin2024videolavit}; unlike them, our codec runs online on generated frames or WAM observations and stores multi-scale RGB tubelets rather than residuals, so a pretrained video tokenizer encodes them directly.
For generation, models use deeply compressed or flexible-length latents for all frames~\cite{hacohen2024ltx,xie2025sana,he2026dcgen,bachmann2025flextok,atanov2026videoflextok,ye2026infotok}, or compress the history in particular: they keep it at coarser resolution or detail~\cite{jin2025pyramidal,chandratreya2026millivid}, patchify frames that are farther in the past or deemed less important with larger kernels~\cite{zhang2025framepack,gu2025long,yuan2026helios,an2026onestory}, or learn to encode or query it~\cite{zhang2026tinyhistory,wu2025pack,yu2026memlearner}.
Within the KV cache, training-free methods compress the history~\cite{yi2026deep,xu2026recap,wu2026worldtrace} or retrieve evicted chunks by camera pose and prune tokens redundant with an anchor frame~\cite{yi2026worldkv}; concurrently, DeCoPrune~\cite{xiao2026decoprune} prunes cached tokens that are easy to denoise, and MosaiChunk~\cite{zhang2026mosaichunk} learns a router that composites a fixed budget of past KV entries for a frozen generator.\looseness=-1

\section{Preliminaries}
\label{sec:prelim}

\paragraph{Video diffusion.}
A pretrained video VAE compresses RGB frames into compact latents $x$, with every window of $n$ frames corresponding to one latent frame. A tubelet $c=(w,y,x,s)$, an $s\times s$ RGB box at $(y,x)$ held for the $n$ frames of window $w$, thus corresponds to a region of the latent frame of window $w$.
A video diffusion model generates the latents of a whole video jointly.
With flow matching, it noises them as $x_t=(1-t)\,x+t\,\epsilon$, $\epsilon\sim\mathcal{N}(0,I)$, and trains a diffusion transformer (DiT) $v_\theta$ with bidirectional attention over all frames to regress the velocity~\cite{liu2023flow}.
\paragraph{Autoregressive diffusion} splits the latents into $Q$ chunks, each corresponding to one or more latent frames, and generates them in order, factorizing their joint distribution as $p(x^{1:Q})=\prod_{q=1}^{Q}p(x^q\mid x^{<q})$.
Its attention is block-causal, so chunk $q$ sees the earlier chunks only through the keys and values of its context $h^q=x^{<q}$, which form its KV cache at inference, and the loss becomes
$  \mathcal{L}_{\mathrm{AR}}(\theta)=\mathbb{E}_{q,t,\epsilon}\big\|v_\theta(x^q_t;t,h^q)-(\epsilon-x^q)\big\|_2^2,
  \label{eq:ar}
$
with $G_\theta=x^q_t-t\,v_\theta$ the conditional mean of chunk $q$.
The cache grows linearly with the history, and every new chunk attends to all of it; to bound both, prior work keeps only an attention sink, the dense cache of the first frame, which we call the sink frame, and the most recent chunks~\cite{xiao2024streamingllm,huang2025selfforcing,yang2026longlive}.
\method keeps the rest as codec memory (\cref{sec:method:cond}).

\paragraph{World action models (WAMs)}~\cite{ye2026dreamzero,li2026lingbotva,yuan2026fastwam,nvidia2026cosmos3} apply autoregressive diffusion to robot control.
Each generated chunk comprises future video frames and actions, which are noised and denoised jointly under the same flow-matching loss, and the video and action tokens of a chunk attend to each other.
After the robot executes the actions, the new observation is encoded into the context.

\section{CodecMem}
\label{sec:method}
\begin{figure}[t]
  \centering
  \includegraphics[width=\linewidth]{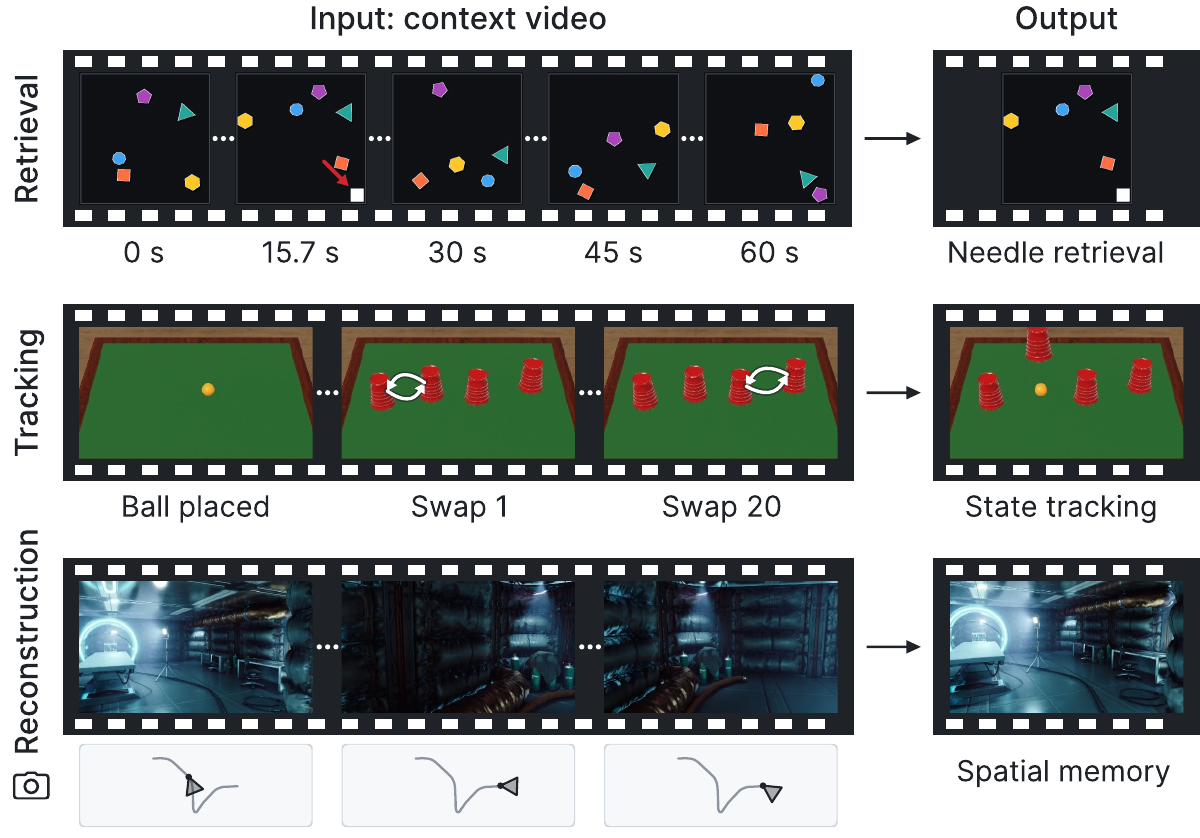}
  \caption{\textbf{Three tasks of our long-context benchmark.} Retrieval, tracking, and spatial memory use different context aspects.}
  \label{fig:benchmarks}
\end{figure}

We introduce a causal video codec that encodes each past window into the multi-scale RGB tubelets that its motion-compensated prediction gets most wrong (\cref{sec:method:codec}).
We then show how to condition the model on these tubelets (\cref{sec:method:cond}), and finally how to leverage the codec memory for video generation and world action models (\cref{sec:method:ar}).

\subsection{Tubelet Codec}
\label{sec:method:codec}
We propose an online tubelet codec that adaptively stores only what motion in the video cannot predict.
Besides reference frames, classic codecs~\cite{wiegand2003h264,sullivan2012hevc} transmit motion vectors and residuals, from which a decoder rebuilds each frame.
Our codec's reference $\hat I_0$ is its own reconstruction of the frame before each window; for the first window, this is the sink frame, which the codec keeps whole.
Our key insight is that a video model needs neither motion vectors nor residuals: the model can infer predictable motion from sparse tubelet observations, so the codec can allocate its entire budget to RGB tubelets (see~\cref{tab:tubelet_ablation} for a comparison with flow and residuals).
Tubelets also need no new encoder: each corresponds to a region of the VAE latents (\cref{sec:prelim}).

\paragraph{Tubelet representation for video codec.}
Our codec processes one window at a time, so in this section we drop the window index $w$ and assume frame indices are local to the window. Our codec represents each window $I_{1:n}\in\mathbb{R}^{n\times H\times W\times 3}$ with a set $\mathcal{T}$ of at most $K$ tubelets. %
We let each tubelet's spatial extent vary, with $s\in\mathcal{S}=\{32,64,128,256\}$ pixels (\cref{fig:method}).
Every tubelet is resized to $32\times32$, whatever its scale, so all tubelets cost the same: a large tubelet covers a region that changes coherently, such as a background revealed by camera motion, at low resolution, while a small tubelet preserves fine detail locally.

\paragraph{Flow-driven tubelet selection.}
The codec first predicts each window from the past, so that only what the past cannot explain is encoded into tubelets.
A fast, off-the-shelf optical flow~\cite{kroeger2016dis} estimates a low-resolution flow $m_1\in\mathbb{R}^{H/8\times W/8\times 2}$ from the window's first frame $I_1$ back to $\hat I_0$.
The codec predicts each frame by warping the previous prediction with $m_1$, $P_k=\mathcal{W}(P_{k-1},m_1)$ from $P_0=\hat I_0$, where $\mathcal{W}(X,f)$ warps an image $X$ with a flow $f$ (\cref{fig:method}).
For efficiency, the prediction reuses $m_1$ for every frame, so it assumes constant motion within the window.

Flow warping fails to explain complex motion or the appearance of novel content, and tubelets correct it there:
$\Pi_{\mathcal T}(P_{1:n})$ pastes the tubelets of $\mathcal T$ into reconstructed window $P_{1:n}$, leaving the squared prediction error $E_{\mathcal T}=\|\Pi_{\mathcal T}(P_{1:n})-I_{1:n}\|_2^2$.
We refer to the set of all $s\times s$ tubelets that fit in the frame on a stride-$s$ grid at every scale $s\in\mathcal{S}$ as the candidates $\mathcal{C}$.
The tubelets of all scales compete for the same budget, and the codec seeks the set of at most $K$ that corrects the prediction the most:
\begin{equation}
  \mathcal{T}^\star=\operatorname*{arg\,min}_{\mathcal{T}\subseteq\mathcal{C},\,|\mathcal{T}|\le K}\ E_{\mathcal T}.
  \label{eq:objective}
\end{equation}

The codec approximates $\mathcal{T}^\star$ greedily: starting from $\mathcal{T}=\emptyset$, it repeatedly adds the candidate $c$ that lowers the current $E_{\mathcal T}$ most. After selecting an additional tubelet, the codec re-scores the candidates that overlap it, updating $E_{\mathcal T}$. A quality gate $\gamma$ makes the codec adaptive: candidates whose prediction already exceeds $\gamma$ in PSNR are skipped so easy-to-predict tubelets are never selected. Selection ends at $K$ tubelets or once every candidate's prediction exceeds $\gamma$.

After the full selection completes, the codec closes the loop: it pastes the selected tubelets and recomputes the flow based on the new reconstruction. The last reconstructed frame $\hat I_n$ serves as the reference of the next window. In this way, the codec adaptively selects tubelets from a window of frames and its previous reconstruction.

\subsection{Conditioning the DiT on Codec Memory}
\label{sec:method:cond}
Codec memory stores the encoded tubelets of all past windows, $\mathcal{M}=\bigcup_w\{z_c : c\in\mathcal{T}_w\}$, where $\mathcal{T}_w$ holds the tubelets of window $w$ and $z_c$ are the codec tokens of tubelet $c$.
To compute $z_c$, we encode the full video with the pretrained video VAE, crop the latent frame of window $w$ to the region corresponding to $c$, and average-pool the crop to the size of an encoded $32\times32$ tubelet. Cropping and pooling keep the tokens in the latent distribution the video model was pretrained on, so we reused the VAE as is.

\paragraph{Scale embedding and mixed-resolution RoPE.}
Tubelets of every scale produce tokens of the same shape, but those larger than $32\times32$ represent a larger RGB region at lower fidelity, so the memory mixes tokens of different spatial granularity.
We add a learned scale embedding $e_s$, one per scale in $\mathcal{S}$, to every codec token, and apply phase-aligned RoPE~\cite{wu2026phase,chao2026foveated}: each token takes the position of the region it covers, at the latent index $w$ of its window and sub-sampled from the dense token grid, so the model knows both the size and the location of each token.

\paragraph{Causal codec memory.}
Chunk $q$ attends to the same context $h^q$ as in \cref{sec:prelim}, but we rebuild it: instead of every earlier chunk, it holds the sink $x^{\mathrm{sink}}$,
the codec memory $\mathcal{M}^{1:q-2}$ of chunks $1$ to $q-2$, and the recent chunk $x^{q-1}$,
\begin{equation}
  h^q=x^{\mathrm{sink}}\oplus\mathcal{M}^{1:q-2}\oplus x^{q-1},
  \label{eq:layout}
\end{equation}
where $\oplus$ concatenates tokens.
The recent chunk stays at full resolution for two reasons: the new chunk continues it, and in streaming generation the codec can convert it into codec memory while the new chunk is generated, adding no latency.
Codec tokens are causal: they attend only to the sink and to the codec tokens of their own and earlier chunks, so their keys and values are computed only once.
Codec memory grows by at most $K$ tubelets per window.

\subsection{Video Generation and World Action Models}
\label{sec:method:ar}
Next, we discuss how we adapt codec memory to downstream video generation tasks: camera control, long video generation, and WAMs.

\paragraph{Camera control.}
We adapt the frame-wise camera control of PRoPE~\cite{li2025prope} to tubelets.
PRoPE encodes, inside attention, the relative projective transform between the cameras of each query and key token, together with the RoPE of their positions in the frame.
We derive the PRoPE of a tubelet from the camera of its window and from our mixed-resolution RoPE (\cref{sec:method:cond}), which accounts for its position and scale.
We also add to every token a learned embedding of the camera ray through its center, which tells the model its viewing direction.
We run the codec on the full context video and then keep the windows whose camera views overlap with the target view.

\paragraph{Long video generation.}
For long video generation, we show that codec memory is compatible with few-step distillation.
We distill a few-step streaming generator in four stages.
First, we train a dense chunk-wise causal model, which attends to its full history, with teacher forcing and diffusion forcing~\cite{chen2024diffusionforcing}.
Second, we fine-tune it with codec memory (\cref{eq:layout}).
Third, following~\cite{zhu2026causalforcing}, we initialize a few-step student with codec memory by regressing it onto ODE trajectories of this codec model.
Finally, we train the codec student with a DMD~\cite{yin2024dmd} loss and a GAN~\cite{yin2024improved} loss to a frozen bidirectional teacher on its self rollouts~\cite{huang2025selfforcing}.
During training, the codec memory is also built online from these self rollouts, as at inference. During inference, the codec reads each generated chunk after decoding, and since its latents already exist, each $z_c$ is computed from them rather than by re-encoding the decoded frames.

\paragraph{World action models.}
We add our long-context codec memory to the Cosmos~3 policy~\cite{nvidia2026cosmos3} with causal teacher forcing.
A WAM's history is observed rather than generated: after the robot executes an action chunk, the codec runs on the new observations and adds them to the memory for the next rollout.
The pretrained VAE encodes the tubelets of these observations.
We group codec tokens of each executed chunk with its action tokens into one block.

\section{Experiments}
\label{sec:experiments}
\begin{table*}[t]
  \centering
  \footnotesize
  \setlength{\tabcolsep}{5.19pt}
  \setlength{\aboverulesep}{0pt}\setlength{\belowrulesep}{0pt}\setlength{\extrarowheight}{0.5pt}
  \caption{\textbf{Main results on the three tasks of our long-context benchmark: retrieval, tracking, and spatial memory.} We compare \method to the compressed-memory baselines, along with dense attention and VSA, which retain the full memory. Colors mark the \colorbox{rankfirst}{best}, \colorbox{ranksecond}{second} and \colorbox{rankthird}{third} limited-budget result in each column. \textsuperscript{\dag}Inference-time pruning on the dense-attention backbone. \textsuperscript{\ddag}Recomputes its context at every step. \textsuperscript{\S}KV of all frames offloaded to CPU. \textsuperscript{\P}Frozen dense-attention backbone and router distilled from it. The KV cache size measured in efficiency is the maximum KV for 30s context length and we will specify the token budget of each task in Supp.}

  \label{tab:main}
  \newcommand{\bandsplit}[1]{\multicolumn{8}{>{\columncolor{bandgray}}l!{\color{gray!75}\vrule}}{\textit{#1}} & \multicolumn{4}{>{\columncolor{bandgray}}l}{} \\}%
  \begin{tabular}{lccccccc!{\color{gray!75}\vrule}cccc}
    \toprule
    \rule{0pt}{2.9ex}\multirow{2}{*}{\textbf{Method}} & \multicolumn{2}{c}{\textbf{Retrieval}} & \multicolumn{2}{c}{\textbf{Tracking}} & \multicolumn{2}{c}{\textbf{Spatial memory}} & \multirow{2}{*}{\shortstack{Avg.\\rank$\downarrow$}} & \multicolumn{3}{c}{\textbf{Efficiency}} & \multirow{2}{*}{\shortstack{Avg.\\rank$\downarrow$}} \\
    \cmidrule(lr){2-3} \cmidrule(lr){4-5} \cmidrule(lr){6-7} \cmidrule(lr){9-11}
    \rule[-1.2ex]{0pt}{3.4ex}& fg-PSNR$\uparrow$ & fg-SSIM$\uparrow$ & In-dist.$\uparrow$ & Extrap.$\uparrow$ & PSNR$\uparrow$ & LPIPS$\downarrow$ & & Cache$\downarrow$\,{\scriptsize GB} & Train$\downarrow$\,{\scriptsize PF} & Infer.$\downarrow$\,{\scriptsize PF} & \\
    \midrule
    \bandsplit{Full memory, unlimited budget}
    Dense attention & 22.09 & 0.901 & 99.6 & 85.2 & 20.12 & 0.256 & -- & 39.7 & 17.65 & 5.73 & -- \\
    VSA~\cite{zhang2025vsa} & 19.09 & 0.851 & 99.6 & 79.0 & 20.27 & 0.265 & -- & 40.3 & 5.82 & 1.85 & -- \\
    \midrule
    \bandsplit{Compressed memory, limited budget}
    WorldKV~\cite{yi2026worldkv} & 7.16 & 0.213 & \third{99.4} & \second{81.4} & \third{19.19} & \third{0.303} & \second{5.3} & 19.8 & 17.65\textsuperscript{$\dag$} & 1.87 & 10.7 \\
    MosaiChunk~\cite{zhang2026mosaichunk} & \second{15.76} & \second{0.667} & 51.1 & 31.9 & 16.36 & 0.500 & 8.3 & 39.7 & 17.65\textsuperscript{\P} & 1.95 & 11.3 \\
    DeCoPrune~\cite{xiao2026decoprune} & 7.80 & 0.256 & \first{99.6} & 73.3 & 17.63 & 0.403 & \second{5.3} & 5.2 & 17.65\textsuperscript{$\dag$} & 13.24 & 9.0 \\
    RECAP-Forcing~\cite{xu2026recap} & 5.83 & 0.148 & \second{99.5} & \third{79.0} & 16.96 & 0.461 & 7.8 & 5.2 & 17.65\textsuperscript{$\dag$} & 1.86 & 8.0 \\
    \cdashline{1-12}
    FramePack~\cite{zhang2025framepack} & 11.14 & 0.425 & 66.5 & 35.0 & 18.10 & 0.390 & \third{6.2} & \first{0.2\textsuperscript{$\ddag$}} & 0.96 & 1.14 & 5.7 \\
    MilliVid~\cite{chandratreya2026millivid} & 10.19 & 0.363 & 95.0 & 61.1 & 17.41 & 0.448 & 6.7 & 5.2 & 0.69 & 0.37 & \third{4.0} \\
    DC-Gen~\cite{he2026dcgen} & \third{14.29} & \third{0.578} & 98.4 & 73.1 & 17.49 & 0.449 & \second{5.3} & \third{4.9} & \second{0.56} & \second{0.29} & \first{2.3} \\
    Helios~\cite{yuan2026helios} & 11.70 & 0.450 & 67.2 & 35.0 & 18.41 & 0.387 & \second{5.3} & 5.2 & 0.87 & 0.38 & 5.0 \\
    GDN~\cite{zhu2026sanawm} & 7.84 & 0.215 & 91.1 & 58.5 & 16.97 & 0.464 & 8.2 & \second{0.9} & 2.45 & 0.85 & 5.7 \\
    TTT~\cite{zhang2026test} & 5.52 & 0.127 & 34.1 & 28.0 & 14.30 & 0.629 & 12.7 & 5.2 & 2.87 & 1.04 & 7.0 \\
    LongLive-RAG~\cite{hu2026longliverag} & 5.44 & 0.128 & 56.6 & 30.8 & 16.73 & 0.443 & 10.8 & 39.7\textsuperscript{\S} & 0.86 & 0.38 & 7.3 \\
    MemLearner~\cite{yu2026memlearner} & 7.52 & 0.214 & 58.4 & 18.9 & \first{20.29} & \first{0.228} & 7.2 & 6.6 & \first{0.25} & \first{0.28} & \third{4.0} \\
    \textbf{\ours} & \first{21.15} & \first{0.879} & \second{99.5} & \first{90.8} & \second{19.97} & \second{0.276} & \first{1.5} & 5.2 & \third{0.64} & \third{0.32} & \second{3.3} \\
    \bottomrule
  \end{tabular}
\end{table*}

\subsection{Setup}
\label{sec:exp:setup}

\paragraph{Benchmarks.}
General-purpose video benchmarks, \eg, VBench~\cite{huang2024vbench}, score open-ended autoregressive rollouts, where memory is entangled with the drift that accumulates over the rollout, so it cannot be studied on its own.
Memory evaluations test spatial memory~\cite{ye2026mind,lian2025loopnav,xiao2025worldmem,yu2025context,huang2025memory} or out-of-sight state changes~\cite{zhang2026mbench,chen2026memobench,duan2026liveworld}, and to our knowledge none tests retrieval, tracking, and spatial memory together with up to 60\,s of context.
Our long-context benchmark does so, with one task per skill whose output is determined by the context: \textit{Needle Watermark} for retrieval, \textit{Cup Shell Game} for tracking, and \textit{Revisit-NVS} for spatial memory (\cref{fig:benchmarks}).
Beyond it, we validate \method on WAMs: on RoboMME~\cite{dai2026robomme}, a benchmark for the memory of robotic generalist policies, and on an in-context pushing task we design, where a policy must infer a scene's hidden physics from its earlier attempts.
For text-to-video generation, we use VBench to score visual quality and text alignment, on long rollouts and after few-step distillation.

\paragraph{Baselines.}
We compare against prior memory methods from four families, which prune or retrieve cached tokens (WorldKV~\cite{yi2026worldkv}, MosaiChunk~\cite{zhang2026mosaichunk}, DeCoPrune~\cite{xiao2026decoprune}, RECAP-Forcing~\cite{xu2026recap}, LongLive-RAG~\cite{hu2026longliverag}), compress the history (FramePack~\cite{zhang2025framepack}, MilliVid~\cite{chandratreya2026millivid}, DC-Gen~\cite{he2026dcgen}, Helios~\cite{yuan2026helios}), blend it into a recurrent state (GDN~\cite{zhu2026sanawm}, TTT~\cite{zhang2026test}) or learn to query it (MemLearner~\cite{yu2026memlearner}).
On each task, we give all of them the same upper bound on the memory budget, while dense attention and VSA~\cite{zhang2025vsa} keep the full history and serve as references.
On RoboMME, we compare against state-of-the-art WAMs: Fast-WAM~\cite{yuan2026fastwam}, LingBot-VA~\cite{li2026lingbotva}, RTP~\cite{liu2026rtp} and Cosmos~3~\cite{nvidia2026cosmos3}, to which we add a keyframe memory.
On VBench, we compare against the state-of-the-art distilled autoregressive models CausVid~\cite{yin2025causvid}, Self Forcing~\cite{huang2025selfforcing} and Causal Forcing~\cite{zhu2026causalforcing}.

\paragraph{Implementation details.}
To isolate the memory mechanism, we port all baselines into the FastGen framework~\cite{fastgen2026} and train them with causal SFT on each of the three tasks of our benchmark, with the same Wan2.1-T2V-1.3B backbone~\cite{wan2025}, training data and schedule on 16 GB300 GPUs.
The inference-time pruning methods (WorldKV, DeCoPrune and RECAP-Forcing) build on the task-specific trained dense-attention model. MosaiChunk trains only its router on it.
We implement \method in CUDA for speed.

\subsection{Long-Context Memory Benchmark}
\label{sec:exp:bench}

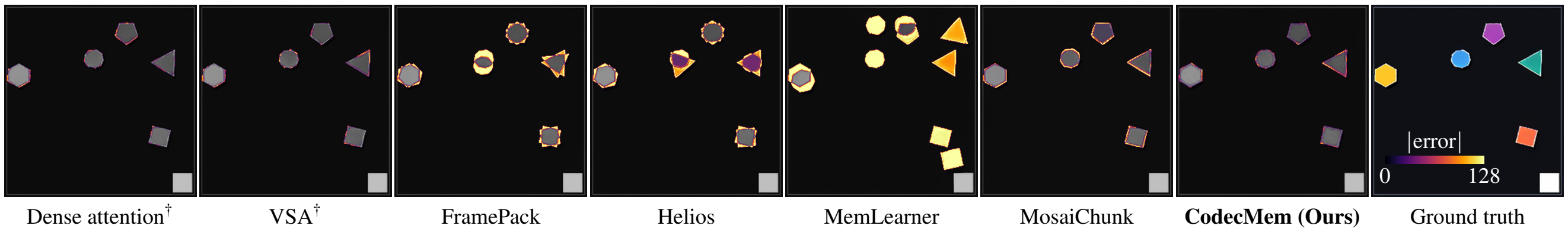
\begin{figure*}[t]
  \centering
  \scriptsize
  \ifdefined\qualw\else\newlength{\qualw}\fi
  \setlength{\tabcolsep}{0.5pt}%
  \renewcommand{\arraystretch}{0.5}%
  \setlength{\qualw}{\dimexpr(\linewidth-14\tabcolsep-2pt)/8\relax}%
  \setlength{\unitlength}{\dimexpr\qualw/256\relax}%
  \newcommand{\nimg}[1]{\includegraphics[width=\qualw,interpolate=true]{figure/qual_needle_overlay/needle_#1.png}}%
  \newcommand{\nframe}[1]{\nimg{#1}}%
  \newcommand{\ngt}{%
    \begin{picture}(256,256)
      \put(0,0){\includegraphics[width=256\unitlength,interpolate=true]{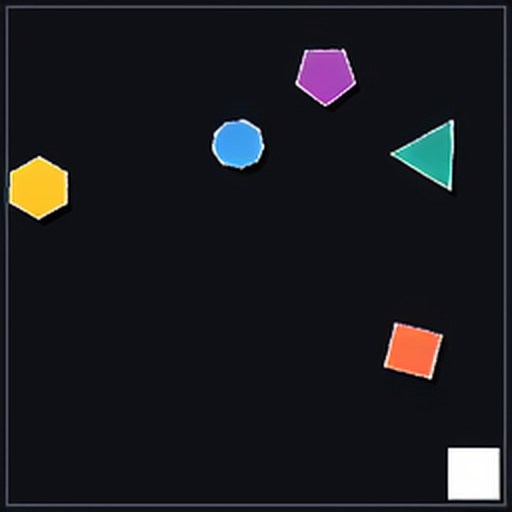}}%
      \put(84,72){\makebox(0,0){\color{white}$|$error$|$}}%
      \put(18,44){\includegraphics[width=132\unitlength,height=10\unitlength]{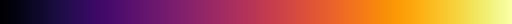}}%
      \put(18,38){\makebox(0,0)[t]{\color{white}0}}%
      \put(150,38){\makebox(0,0)[t]{\color{white}128}}%
    \end{picture}}%
  \begin{tabular}{@{}cccccccc@{}}
    \nframe{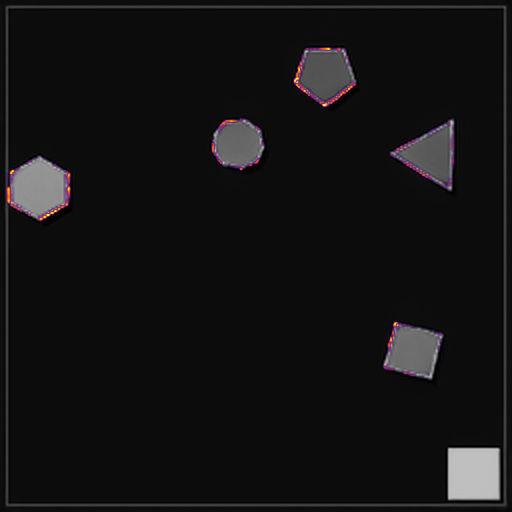} & \nframe{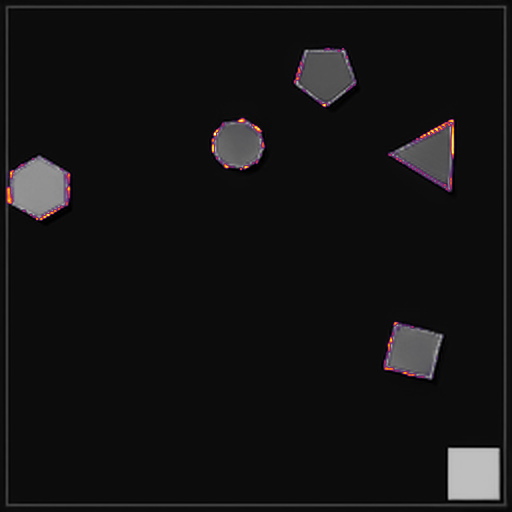} & \nframe{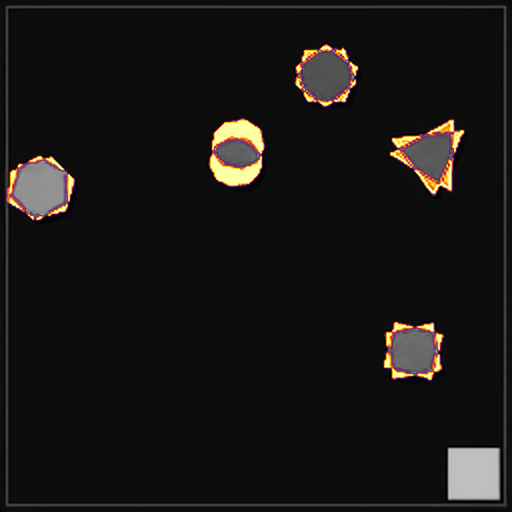} & \nframe{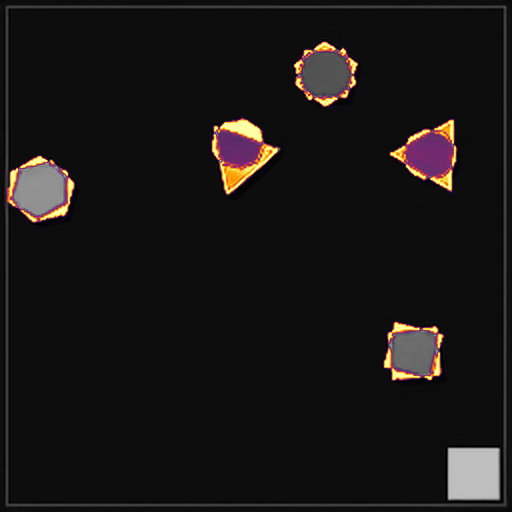} & \nframe{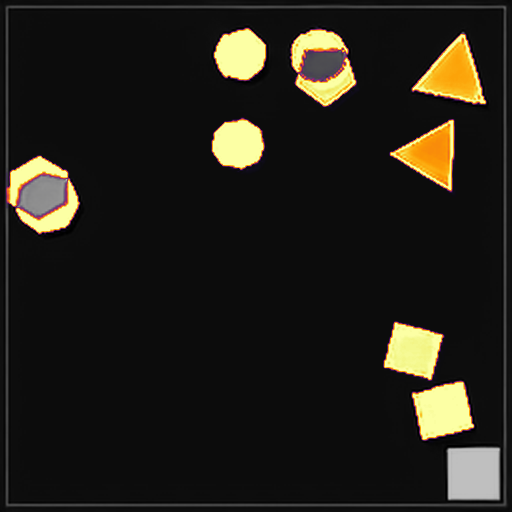} & \nframe{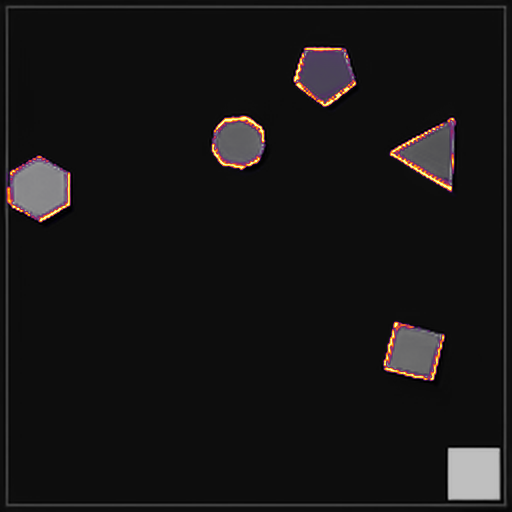} & \nframe{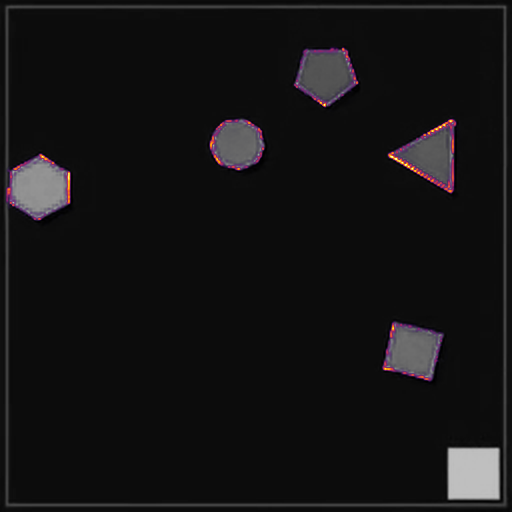} & \ngt \\[1pt]
    Dense attention\textsuperscript{\dag} & VSA\textsuperscript{\dag} & FramePack & Helios & MemLearner & MosaiChunk & \textbf{\ours} & Ground truth
  \end{tabular}
  \caption{\textbf{Qualitative results on Retrieval.} One replayed frame of the watermarked segment, which ended 42\,s before generation, in a held-out clip, in grey, overlaid with its absolute error on the polygons. \method places every polygon as dense attention does, while Helios and FramePack misplace objects and MemLearner loses the segment. \textsuperscript{\dag}Unlimited memory budget at training and inference.}
  \label{fig:qual_needle}
\end{figure*}

\definecolor{qualbox}{HTML}{F59E0B}
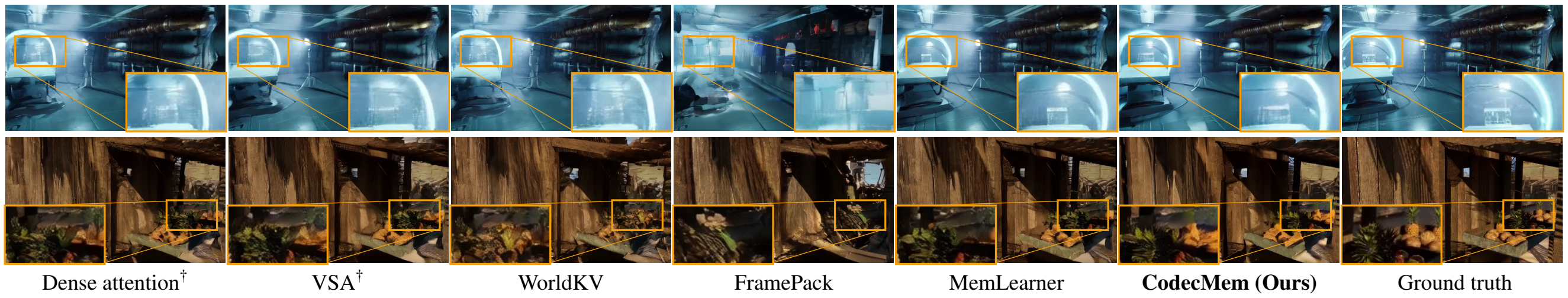
\begin{figure*}[t]
  \centering
  \scriptsize
  \ifdefined\qualw\else\newlength{\qualw}\fi
  \setlength{\tabcolsep}{0.5pt}%
  \renewcommand{\arraystretch}{0.5}%
  \setlength{\qualw}{\dimexpr(\linewidth-12\tabcolsep-2pt)/7\relax}%
  \setlength{\unitlength}{\dimexpr\qualw/448\relax}%
  \newcommand{\qcell}[5]{%
    \begin{picture}(448,256)
      \put(0,0){\includegraphics[width=448\unitlength,interpolate=true]{figure/qual_nvs/#1_#2.png}}
      \linethickness{0.6pt}\color{qualbox}%
      \put(#3,#4){\framebox(99,57){}}%
      \if l#5
        \put(0,0){\begin{tikzpicture}[overlay,x=\unitlength,y=\unitlength]
          \draw[qualbox,line width=0.25pt] (#3,#4+57) -- (0,115.2) (#3+99,#4) -- (200,0);
        \end{tikzpicture}}%
        \put(0,0){\includegraphics[width=200\unitlength,interpolate=true]{figure/qual_nvs/#1_#2_crop.png}}%
        \put(0,0){\framebox(200,115.2){}}%
      \else
        \put(0,0){\begin{tikzpicture}[overlay,x=\unitlength,y=\unitlength]
          \if t#5
            \draw[qualbox,line width=0.25pt] (#3,#4+57) -- (248,115.2) (#3+99,#4+57) -- (448,115.2);
          \else
            \draw[qualbox,line width=0.25pt] (#3,#4) -- (248,0) (#3+99,#4+57) -- (448,115.2);
          \fi
        \end{tikzpicture}}%
        \put(248,0){\includegraphics[width=200\unitlength,interpolate=true]{figure/qual_nvs/#1_#2_crop.png}}%
        \put(248,0){\framebox(200,115.2){}}%
      \fi
    \end{picture}}%
  \newcommand{\qrow}[4]{%
    \qcell{#1}{fa}{#2}{#3}{#4} & \qcell{#1}{vsa}{#2}{#3}{#4} & \qcell{#1}{worldkv}{#2}{#3}{#4} &
    \qcell{#1}{framepack}{#2}{#3}{#4} & \qcell{#1}{memlearner}{#2}{#3}{#4} &
    \qcell{#1}{ours}{#2}{#3}{#4} & \qcell{#1}{gt}{#2}{#3}{#4} \\[1pt]}%
  \begin{tabular}{@{}ccccccc@{}}
    \qrow{standard-30-12}{21}{133}{r}
    \qrow{fresh-5-26}{330}{69}{l}
    Dense attention\textsuperscript{\dag} & VSA\textsuperscript{\dag} & WorldKV & FramePack & MemLearner & \textbf{\ours} & Ground truth
  \end{tabular}
  \caption{\textbf{Qualitative results on Revisit-NVS.} Each row is a revisited target frame in a held-out Isekai3D clip, with the orange box magnified. \method stays close to the ground truth and keeps detail the bounded-KV baselines blur or lose. \textsuperscript{\dag}Unlimited memory budget.}
  \label{fig:qual_nvs}
\end{figure*}

\paragraph{Retrieval.}
This task adapts retrieval to generation: the model observes 60\,s of moving polygons on a black background, of which a 4\,s segment carries a watermark, and must then generate that segment. We use masked foreground fg-PSNR and fg-SSIM to isolate error to the ground-truth polygon locations.
The best baselines are MosaiChunk, whose learned router composites the cached tokens, and DC-Gen, which compresses every frame uniformly; all other methods struggle to reconstruct the needle above 12\,dB in fg-PSNR.
\method selects by prediction error, not importance or age, so it keeps the segment: it far exceeds every baseline, surpasses the unlimited-budget VSA and nears dense attention (\cref{fig:qual_needle}).

\paragraph{Tracking.}
This task tests hidden state tracking: after observing which cup covers a ball, each model must remember its location as the cups swap to uncover it correctly at the end. In contrast to retrieval, solving tracking requires reasoning about tokens from every frame.
We test on unseen sequences, in distribution and with more swaps than any training sequence by checking the percentage of correctly uncovered cups.
In distribution, dense attention, its derivative pruning methods, and \method nearly solve the task.
On longer sequences all methods degrade, and only \method surpasses dense attention.

\paragraph{Spatial Memory.}
In this task, each model is given visual context and associated cameras in a static 3D scene and must synthesize novel views near the input trajectory. We generate the training and validation data with Isekai3D~\cite{karp2026isekai3d} in over $200$ scenes. Please see the supplement for more details.
We train baselines with PRoPE~\cite{li2025prope} for camera control (\cref{sec:method:ar}).
MemLearner, designed for spatial reconstruction, leads but fails in retrieval or tracking. \method is second among the limited-budget memories and close to dense attention (\cref{fig:qual_nvs}).

The strengths of the baselines are task-specific: none is in the top three on all three tasks, whereas \method is on every metric, with by far the best average rank. It is also the second most efficient method (\cref{tab:main}).

\subsection{World Action Model}
\label{sec:exp:wam}

\begin{table}[t]
  \centering
  \footnotesize
  \setlength{\tabcolsep}{2.5pt}
  \caption{\textbf{Comparison against WAMs on RoboMME~\cite{dai2026robomme}.} Success rate (\%) per suite and over all tasks.
  }
  \label{tab:robomme}
  \begin{tabular}{lccccc}
    \toprule
    \textbf{Method} & Count.$\uparrow$ & Perm.$\uparrow$ & Ref.$\uparrow$ & Imit.$\uparrow$ & Avg.$\uparrow$ \\
    \midrule
    \band{6}{World-action models}
    Fast-WAM~\cite{yuan2026fastwam} & -- & -- & -- & -- & 11.3 \\
    LingBot-VA~\cite{li2026lingbotva} (time-aware) & \third{27.5} & \third{42.5} & 37.0 & \third{54.5} & \third{40.4} \\
    RTP~\cite{liu2026rtp} & \second{33.5} & \second{51.5} & \second{47.5} & \second{62.0} & \second{48.6} \\
    Cosmos~3~\cite{nvidia2026cosmos3} (keyframes) & 10.0 & 22.5 & \third{37.5} & 45.0 & 28.8 \\
    \textbf{\ours} & \first{88.5} & \first{63.8} & \first{52.2} & \first{80.5} & \first{71.3} \\
    \bottomrule
  \end{tabular}
\end{table}

\paragraph{RoboMME.}
RoboMME~\cite{dai2026robomme} evaluates whether a policy can act on what it saw earlier in the episode, over four suites: counting repetitions, keeping an occluded object in mind, resolving a reference given in an earlier frame, and imitating a demonstrated motion.
We train the Cosmos~3 Nano policy~\cite{nvidia2026cosmos3} with codec memory (\cref{sec:method:ar}) on its public training set and evaluate it in closed loop on the test set (\cref{tab:robomme}); the memory covers the whole episode.
As a baseline with memory, we give the same policy 32 evenly spaced keyframes in place of the codec memory.
\method leads every suite, well ahead of RTP~\cite{liu2026rtp} and this keyframe baseline, and by far the most on Counting, which requires temporally dense memory.

\begin{figure}[t]
  \centering
  \includegraphics[width=\linewidth,trim=0 83.0 0 0,clip]{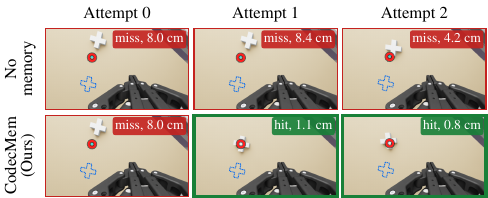}\\
  \includegraphics[width=\linewidth,trim=0 0 0 53.7,clip]{figure/ICL_pushing.pdf}\\[3pt]
  \includegraphics[width=\linewidth,trim=0 0 0 13,clip]{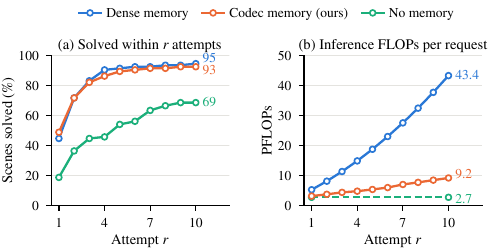}\\[2pt]
  \includegraphics[width=\linewidth,trim=0 107.5 0 0,clip]{figure/push_icl_success_vs_flops_col.pdf}
  \caption{\textbf{In-context learning: codec memory matches dense memory with 4.7$\times$ fewer inference FLOPs.} \textbf{Top}: one unseen scene over three attempts, with the final distance to the target. \textbf{(a)}~Share of the 96 unseen test scenes solved within $r$ attempts in closed-loop simulation. \textbf{(b)}~Inference FLOPs at attempt $r$. }
  \label{fig:push}
\end{figure}

\paragraph{In-context learning.}
In-context learning requires reasoning over a long context: in an environment we build in RoboLab~\cite{yang2026robolab}, the model must learn from clips of its own failed attempts (\cref{fig:push}).
The task is for a robot arm to push an object so that its center stops inside a colored target; the object's mass and friction, the arm's gain, and a heading offset are sampled per scene and never given to the model.
We compare three memories on the Cosmos~3 Nano policy~\cite{nvidia2026cosmos3}: dense memory keeps every history latent frame, ours keeps each attempt's first and last latent frames and tubelets for the rest, and the model without memory sees only the current start frame.
Our method matches dense attention, solving far more scenes than the model without memory, and improving with additional attempts. Like RoboTTT~\cite{jiang2026robottt} shows for VLA policies, we find that scaling context helps WAMs too.
Our codec memory does so with a fraction of the inference FLOPs, especially at higher attempts $r$.

\subsection{Text-to-Video Generation}
\label{sec:exp:t2v}

\begin{figure}[t]
  \centering
  \includegraphics[width=\linewidth]{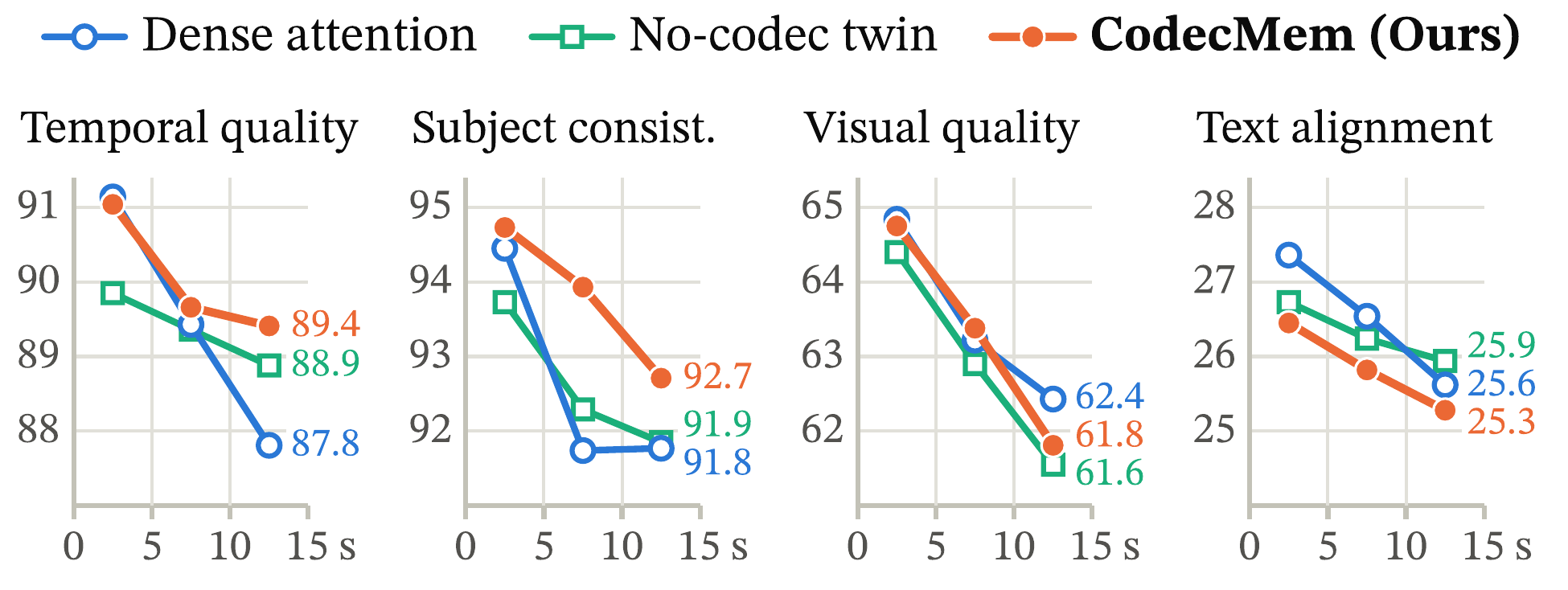}
  \caption{\textbf{Long video generation.} VBench-Long~\cite{huang2024vbench} scores of three causal Wan2.1-T2V-14B variants on the 0--5, 5--10 and 10--15\,s segments of 15\,s videos.}
  \label{fig:t2v_long}
\end{figure}

\begin{table}[t]
  \centering
  \small
  \setlength{\tabcolsep}{7.14pt}
  \caption{\textbf{Comparison with distilled autoregressive video models on VBench.} Baseline numbers are from Causal Forcing~\cite{zhu2026causalforcing}.}
  \label{tab:vbench_compare}
  \begin{tabular}{lccc}
    \toprule
    \textbf{Model} & Total$\uparrow$ & Quality$\uparrow$ & Semantic$\uparrow$ \\
    \midrule
    CausVid~\cite{yin2025causvid} & 81.33 & 83.98 & 70.72 \\
    Self Forcing~\cite{huang2025selfforcing} & 83.74 & 84.48 & \second{80.77} \\
    Causal Forcing~\cite{zhu2026causalforcing} & \second{84.04} & \second{84.59} & \first{81.84} \\
    \textbf{SF+\ours} & \first{84.43} & \first{85.44} & 80.38 \\
    \bottomrule
  \end{tabular}
\end{table}

We test whether codec memory preserves generation quality compared to dense attention on long videos and against published models after few-step distillation.

\paragraph{Long video generation with codec memory.} We train three causal Wan2.1-T2V-14B~\cite{wan2025} variants on 15\,s videos that differ only in their history: all keep the attention sink~\cite{xiao2024streamingllm} and the recent chunk, dense attention also attends to the full history, \method adds the codec memory, and the no-codec twin keeps nothing else. We evaluate them with VBench-Long~\cite{huang2024vbench} on each 5\,s segment (\cref{fig:t2v_long}) following~\cite{guo2025_resampling_forcing}. All three lose quality over time.
On temporal quality, subject consistency and visual quality, \method is above the no-codec twin in every segment, a gain that only the codec memory can explain.
It stays close to dense attention and surpasses it on the last segment for the first two.
On text alignment it is the lowest of the three.

\paragraph{Few-step distillation with codec memory.} To test whether codec memory survives few-step distillation, where it is built from self-generated history, we distill a 4-step streaming generator using Wan2.1-T2V-1.3B in the three stages of \cref{sec:method:ar}; the last stage uses a frozen Wan2.1-T2V-14B as the dense teacher and a GAN loss on its features~\cite{huang2025selfforcing}. On VBench~\cite{huang2024vbench}, it has the best Total and Quality scores among the compared distilled autoregressive models, while its Semantic score is third (\cref{tab:vbench_compare}).

\subsection{Ablations}
\label{sec:exp:ablations}

\begin{table}[t]
  \centering
  \small
  \setlength{\tabcolsep}{5.26pt}
  \caption{\textbf{Ablations of the codec selection policy} on 64 held-out SpatialVID~\cite{wang2026spatialvid} clips. FPS: selection speed on one H100.}
  \label{tab:tubelet_ablation}
  \begin{tabular}{lcccc}
    \toprule
    \textbf{Variant} & PSNR$\uparrow$ & SSIM$\uparrow$ & LPIPS$\downarrow$ & FPS$\uparrow$ \\
    \midrule
    w/o scale embedding & 23.41 & 0.665 & 0.159 & 126 \\
    w/o multi-scale & 24.13 & 0.667 & 0.155 & \second{161} \\
    open-loop selection & 23.71 & 0.659 & 0.153 & \first{553} \\
    motion + residual & 22.53 & 0.632 & 0.157 & 122 \\
    Ours + flow & \second{25.25} & \second{0.704} & \second{0.128} & \third{133} \\
    \textbf{Full model} & \first{25.45} & \first{0.711} & \first{0.125} &  126 \\
    \midrule
    AutoGaze~\cite{shi2026autogaze} selector & \third{24.35} & \third{0.692} & \third{0.131} & 9.6 \\
    \bottomrule
  \end{tabular}
\end{table}

We ablate the codec on generative video reconstruction (\cref{tab:tubelet_ablation}): we train the same Wan2.1-T2V-1.3B backbone with SFT on SpatialVID~\cite{wang2026spatialvid} to generate the full video from the sparse tubelets that the codec selects.
The largest PSNR drops come from storing motion and residuals, as classic codecs do, and from removing the scale embedding, which tells the model the scale of each token.
Open-loop selection, which estimates the flow and the warping error from the input frames instead of the previous reconstruction, cannot correct what earlier windows missed; it and a single scale are clearly worse too.
Replacing some of the tubelets with flow tokens under the same budget is slightly worse: a tubelet gives the model the pixels directly, while flow leaves it to infer them, so our codec stores none (\cref{sec:method:codec}).
The learned selector of AutoGaze~\cite{shi2026autogaze} is less accurate and over 13$\times$ slower than ours, which needs no training.

\section{Conclusion}
\label{sec:conclusion}

We presented \method, a method for fast, adaptive, and complete visual memory. Inspired by traditional video codecs, it allocates multi-scale tubelets where its motion-compensated prediction based on prior context fails.
We show how to condition a causal video model on tokenized tubelets and validate our method extensively across retrieval, tracking, spatial reconstruction, world-action modeling, in-context learning, and long video generation. It potentially opens the door to a new paradigm shift towards using it as a default memory in all future video generative tasks. A promising next step is to generate directly in the adaptive token space, so that generation, like memory, pays only for what changes.

{
    \small
    \bibliographystyle{ieeenat_fullname}
    \bibliography{main}
}

\clearpage
\setcounter{page}{1}
\maketitlesupplementary
\setcounter{section}{0}%
\renewcommand{\thesection}{\Alph{section}}%
\renewcommand{\theHsection}{supp.\Alph{section}}%
\newenvironment{suppitemize}{\setlength{\leftmargini}{1.2em}\begin{itemize}\setlength{\itemsep}{1pt}\setlength{\parskip}{0pt}\setlength{\parsep}{0pt}}{\end{itemize}}

\makeatletter
\newif\ifsupp@grouped
\def\supp@toc{toc}%
\let\supp@addcontentsline\addcontentsline
\renewcommand{\addcontentsline}[3]{\def\supp@ext{#1}%
  \ifx\supp@ext\supp@toc\supp@addcontentsline{stoc}{#2}{#3}\else\supp@addcontentsline{#1}{#2}{#3}\fi}%
\newcommand{\suppcontents}{%
  \noindent{\large\bfseries List of contents}\par\vspace{1pt}%
  \begingroup
  \c@tocdepth=4\relax
  \parindent=0pt\relax\baselineskip=11.5pt\relax
  \def\numberline##1{##1\hskip 1em}%
  \def\supp@entry##1##2##3{\noindent\hspace{##1}##2\nobreak\leaders\hbox to 0.7em{\hss.\hss}\hfill\nobreak\hbox to 1.5em{\hfil ##3}\par}%
  \def\l@section##1##2{\supp@groupedfalse\addvspace{4pt}\noindent{\bfseries ##1\hfill ##2}\par\nobreak\vspace{1pt}}%
  \def\l@subsection##1##2{\supp@groupedtrue\supp@entry{1.5em}{##1}{##2}}%
  \def\l@paragraph##1##2{\supp@entry{\ifsupp@grouped 3em\else 1.5em\fi}{##1}{##2}}%
  \let\l@subsubsection\l@paragraph \let\l@subparagraph\l@paragraph
  \@starttoc{stoc}%
  \endgroup
  \vspace{4pt}}
\makeatother
\noindent
\textbf{Overview.} This supplement provides the details of CodecMem in \cref{sec:suppl:algorithm}, experimental details in \cref{sec:suppl:expdetails}, additional results in \cref{sec:suppl:results} and limitations in \cref{sec:suppl:limitations}.
Videos of the results are on the supplementary web page.
\par\addvspace{6pt plus 2pt minus 2pt}
\suppcontents

\section{Tubelet Codec and Codec Memory}
\label{sec:suppl:algorithm}

\cref{alg:codecmem} demonstrates the loop of an autoregressive diffusion model with codec memory: each request denoises
future video and actions, executes the actions, selects tubelets from the new observations, and updates the KV
cache. Video generation runs the same loop without actions, on its own decoded chunk $\mathcal{D}(\hat{x}^q_0)$ in place of the observations $O^q$.
There, the sink is also generated, and the codec tokens are cropped and pooled from the chunk's latents instead of being encoded.
\cref{tab:notation} lists the symbols.

\paragraph[Tubelet selection]{Tubelet selection.}
We detail how the greedy selection scores a candidate and pastes a tubelet.
A tubelet $c$ is stored as a $32\times32$ thumbnail $I^{\downarrow}_{1:n}[c]$, so the codec scores and pastes $\tilde I_{1:n}[c]$, this thumbnail resized bilinearly back to its $s\times s$ box, instead of the original pixels: a coarse tubelet gets credit only for the detail that its thumbnail keeps. $X[c]$ crops a window $X$ to this box.
The score of a candidate is the squared error that it would remove if it replaced its whole box,
\begin{equation}
  \begin{aligned}
    g(c) = {}&\big\| \Pi_{\mathcal T}(P_{1:n})[c] - I_{1:n}[c] \big\|_2^2\\
    &- \big\| \tilde I_{1:n}[c] - I_{1:n}[c] \big\|_2^2,
  \end{aligned}
  \label{eq:gain}
\end{equation}
that is, the error of the current prediction, with the tubelets selected so far pasted in, minus the error of the tubelet.
Once the current prediction reaches a PSNR of $\gamma$ inside the box of a candidate, over the $n$ frames, the candidate is skipped: its score is set to $-\infty$.
Selection keeps adding the candidate with the highest score until $K$ tubelets are selected or no candidate has a positive score.
During selection, pasting a tubelet compares it with the prediction block by block, where a block is the $(s/32)\times(s/32)$ pixels that one thumbnail pixel covers in one frame, a single pixel for a 32-pixel tubelet.
Each block keeps whichever of the two is closer to the original frames, even though the tubelet as a whole lowers the error of its box, and $\Pi_{\mathcal T}$ pastes the selected tubelets in the order of their selection.
In every block, the result is at least as close to the original frames as the tubelet, so pasting removes at least $g(c)$.

\paragraph[Prediction and reconstruction]{Prediction and reconstruction.}
A window holds $n=4$ frames, as one latent frame does in all the VAEs we use; MiniMax-H3 encodes each 17-frame chunk separately, as one latent for the first frame and one for each further 4 frames.
We estimate the flow $m_1$ with DIS~\cite{kroeger2016dis} on grayscale frames at half resolution, without variational refinement and with its finest pyramid level at a quarter of the frame resolution; it has one vector per $8\times8$ tile.
The warp is backward, $\mathcal{W}(X,f)(p)=X(p+f(p))$ at every pixel $p$.
Every flow is set to zero in the tiles where warping lowers the mean absolute error by less than 0.1, on the 0--255 scale, compared with copying the reference.
After selection, $\mathrm{Recon}$ rebuilds the window frame by frame: $\hat I_k$ is $\hat I_{k-1}$ warped with a new flow $\mathrm{Flow}(\hat I_{k-1}, I_k)$, and each selected tubelet then overwrites the blocks where it is closer to $I_k$ than the warped frame.
The last frame $\hat I_n$ is the reference $\hat I_0$ of the next window.
The first window of an in-context pushing attempt or a MiniMax-H3 chunk instead takes an original frame of that attempt or chunk as its reference.

\paragraph[Memory update]{Memory update.}
Every history token enters the KV cache once.
We reuse the KV cache of all earlier observations or generated chunks, and run the codec only on the latest chunk to update it.
The sink, here the instruction $\ell$ and the first observation, is cached at the start.
Each observed chunk $x^q$ is cached when it arrives, attending to the sink and to the codec memory of chunks $1$ to $q-2$.
Its codec tokens $z^q$ are the VAE-encoded $32\times32$ thumbnails of its tubelets, each with its scale embedding, one token per tubelet in the world action models: the VAE encodes the four thumbnails of a tubelet after a mid-gray frame, and we keep the latent of the four thumbnails.
The scale embedding is a fixed sinusoid of $\log_2{s}$ in the world action models and learned in the video generation models.
The tokens join the memory, and the dense chunk $x^{q-1}$ is then removed.
In RoboMME the dense part is smaller than $x^{q-1}$: only the newest latent stays dense, with the wrist-view tokens of up to 7 latents before it.
The codec memory covers the front view of every earlier latent, those of chunk $q-1$ included, and older wrist views are dropped.
In-context pushing keeps the first and last latent of every attempt dense and removes nothing.

\begin{algorithm}[t]
\caption{Autoregressive rollout with codec memory}
\label{alg:codecmem}
\begin{algorithmic}[1]
\Require Instruction $\ell$, denoise timesteps $\{t_1,\dots,t_T\}$, requests $Q$
\Require Tubelet budget $K$, quality gate $\gamma$, candidates $\mathcal{C}$, VAE encoder $\mathcal{E}$
\Require WAM $G_\theta$, sampler $\Psi$, environment
\Require Window length $n$, optical flow $\mathrm{Flow}$, warp $\mathcal{W}$
\State Observe $o^0$; \ $x^{\mathrm{sink}} \gets \ell \oplus \mathcal{E}(o^0)$
\State Initialize $\mathcal{M} \gets \emptyset$, \ $x^0 \gets \emptyset$, \ $\hat{I}_0 \gets o^0$
\For{$q = 1,\dots,Q$}
  \State $h^q \gets x^{\mathrm{sink}} \oplus \mathcal{M}^{1:q-2} \oplus x^{q-1}$
  \State Initialize $x^q_{t_T}, a^q_{t_T} \sim \mathcal{N}(0, I)$ \Comment{video, actions}
  \For{$j = T,\dots,1$}
    \State $(\hat{x}^q_0, \hat{a}^q_0) \gets G_\theta(x^q_{t_j}, a^q_{t_j}; t_j, h^q)$
    \State $(x^q_{t_{j-1}}, a^q_{t_{j-1}}) \gets \Psi_j\big(x^q_{t_j}, a^q_{t_j}, \hat{x}^q_0, \hat{a}^q_0\big)$
  \EndFor
  \State Execute $\hat{a}^q_0$; \ observe frames $O^q$
  \State $x^q \gets \mathcal{E}(O^q)$ \Comment{attends to $x^{\mathrm{sink}} \oplus \mathcal{M}^{1:q-2}$}
  \State Initialize codec tokens $z^q \gets \emptyset$
  \For{each $n$-frame window $I_{1:n}$ of $O^q$}
    \State $m_1 \gets \mathrm{Flow}(\hat{I}_0, I_1)$; \ $P_k \gets \mathcal{W}(P_{k-1}, m_1)$
    \State Score $g(c)$ for all $c \in \mathcal{C}$; \ $\mathcal{T} \gets \emptyset$ \Comment{\cref{eq:gain}}
    \While{$|\mathcal{T}| < K$ \textbf{and} $\max_{c \notin \mathcal{T}} g(c) > 0$}
      \State $c^\star \gets \arg\max_{c \notin \mathcal{T}} g(c)$; \ $\mathcal{T} \gets \mathcal{T} \oplus c^\star$
      \State Re-score the candidates that overlap $c^\star$
    \EndWhile
    \State $\hat{I}_0 \gets \mathrm{Recon}(\hat{I}_0, I_{1:n}, \mathcal{T})$ \Comment{closed loop}
    \State $z^q \gets z^q \oplus \{\mathcal{E}(I^{\downarrow}_{1:n}[c]) + e_{s(c)} : c \in \mathcal{T}\}$
  \EndFor
  \State $\mathcal{M} \gets \mathcal{M} \oplus z^q$ \Comment{attends to $x^{\mathrm{sink}} \oplus \mathcal{M}^{1:q}$}
  \State Evict $x^{q-1}$
\EndFor
\end{algorithmic}
\end{algorithm}

\begin{table}[t]
  \centering
  \footnotesize
  \renewcommand{\arraystretch}{1.08}
  \caption{\textbf{Symbols of \cref{alg:codecmem}.}}
  \label{tab:notation}
  \begin{tabular}{@{}p{0.21\linewidth}@{\hspace{8pt}}>{\raggedright\arraybackslash}p{\dimexpr0.79\linewidth-8pt\relax}@{}}
    \toprule
    \textbf{Symbol} & \textbf{Meaning} \\
    \midrule
    \multicolumn{2}{@{}l}{\textit{Generation}} \\
    $\ell$ & text instruction \\
    $Q$ & number of requests; each generates one chunk \\
    $t_1,\dots,t_T$ & denoising timesteps \\
    $G_\theta$ & world action model \\
    $x^q_{t}$, $a^q_{t}$ & noisy video latents and actions of chunk $q$ at timestep $t$ \\
    $\hat x^q_0$, $\hat a^q_0$ & predicted clean video latents and actions \\
    $\Psi_j$ & step $j$ of the sampler $\Psi$, from $t_j$ to $t_{j-1}$ \\
    $o^0$, $O^q$ & first observation; frames observed after request $q$ \\
    $\mathcal{E}$ & VAE encoder \\
    $x^q$ & latents of the observed chunk $q$ \\
    \midrule
    \multicolumn{2}{@{}l}{\textit{Memory}} \\
    $x^{\mathrm{sink}}$ & sink: the instruction and the first observation \\
    $\mathcal{M}^{1:q}$ & codec memory of chunks $1$ to $q$ \\
    $z^q$ & codec tokens of chunk $q$ \\
    $h^q$ & context that chunk $q$ attends to \\
    $\oplus$ & concatenation \\
    \midrule
    \multicolumn{2}{@{}l}{\textit{Codec}} \\
    $I_{1:n}$ & a window of $n$ frames \\
    $\hat I_0$ & reference: the codec's reconstruction of the frame before the window \\
    $m_1$ & optical flow from $I_1$ back to $\hat I_0$ \\
    $\mathrm{Flow}$, $\mathcal{W}$, $P_k$ & optical flow (DIS); warping with a flow; predicted frame $k$ \\
    $\mathcal{C}$, $K$ & candidate tubelets; tubelet budget of a window \\
    $\gamma$ & quality gate, in PSNR \\
    $g(c)$ & score of candidate $c$, \cref{eq:gain} \\
    $\mathcal{T}$, $c^\star$ & selected tubelets; candidate with the highest score \\
    $\mathrm{Recon}$ & the codec's reconstruction of the window \\
    $I^{\downarrow}_{1:n}[c]$ & $32\times32$ thumbnail of tubelet $c$ \\
    $e_{s(c)}$ & embedding of the scale of tubelet $c$ \\
    \bottomrule
  \end{tabular}
\end{table}

\section{Experimental Details}
\label{sec:suppl:expdetails}

\subsection{Long-Context Memory Benchmark}

\begin{table}[t]
  \centering
  \footnotesize
  \setlength{\tabcolsep}{7.12pt}
  \caption{\textbf{Data and training settings of the three tasks.}}
  \label{tab:tasks}
  \begin{tabular}{@{}lccc@{}}
    \toprule
    & \textbf{Retrieval} & \textbf{Tracking} & \textbf{Reconstruction} \\
    \midrule
    \multicolumn{4}{@{}l}{\textit{Data}} \\
    Context & 60\,s & 1--15 swaps & 5--30\,s \\
    Target & 4\,s & cup reveal & 3\,s \\
    Resolution & $256\times256$ & $256\times256$ & $256\times448$ \\
    Training clips & 4,750 & 28,500 & 41,942 \\
    Test clips & 48 & 1,500 + 400 & 320 \\
    \midrule
    \multicolumn{4}{@{}l}{\textit{Training}} \\
    Steps & 10k & 15k & 20k \\
    Batch size & 32 & 128 & 64 \\
    Learning rate & $10^{-5}$ & $5\times10^{-5}$ & $5\times10^{-5}$ \\
    Warm-up steps & 1k & 500 & 500 \\
    Schedule & constant & constant & cosine to $5\times10^{-6}$ \\
    AdamW $\beta_2$ & 0.999 & 0.999 & 0.95 \\
    Gradient clipping & 2.5 & 1.0 & 1.0 \\
    EMA decay & -- & 0.999 & 0.999 \\
    \bottomrule
  \end{tabular}
\end{table}

\paragraph[Benchmark tasks]{Benchmark tasks.}
\cref{tab:tasks} lists the data and the training settings of the three tasks. All videos run at 18\,fps.
In tracking, a ball is hidden under one of 2--6 cups; we train on 1--15 swaps and test on 1,500 clips in distribution and on 400 clips with 17--20 swaps.
In reconstruction, a clip pairs a context with a target from the same Isekai3D scene.

\paragraph[Training details]{Training details.}
All methods on the benchmark start from the Wan2.1-T2V-1.3B weights and share the training settings of \cref{tab:tasks} on each task.
We use AdamW with $\beta_1=0.9$, $\epsilon=10^{-8}$ and weight decay 0.01, and warm up the learning rate linearly.
For the inference-time pruning methods, we train a dense-attention model with these settings and prune its tokens at inference, without \mbox{further training}.

\paragraph[Baselines]{Baselines.}
All baselines run in the FastGen framework~\cite{fastgen2026} on the same Wan2.1-T2V-1.3B backbone as \method:
\begin{suppitemize}
  \item \emph{Ported from the authors' code}: VSA~\cite{zhang2025vsa}, GDN~\cite{zhu2026sanawm}, TTT~\cite{zhang2026test}, LongLive-RAG~\cite{hu2026longliverag}, DC-Gen~\cite{he2026dcgen}, \mbox{MosaiChunk}~\cite{zhang2026mosaichunk} and RECAP-Forcing~\cite{xu2026recap}.
  \item \emph{Reimplemented from the papers}: FramePack~\cite{zhang2025framepack}, \mbox{Helios}~\cite{yuan2026helios}, MilliVid~\cite{chandratreya2026millivid}, MemLearner~\cite{yu2026memlearner}, \mbox{DeCoPrune}~\cite{xiao2026decoprune} and WorldKV~\cite{yi2026worldkv}.
\end{suppitemize}

\paragraph[Memory budget]{Memory budget.}
The budget caps the tokens that the codec memory keeps, and it differs by model.
The text-to-video model keeps at most 12.5\% of the dense tokens of each window, and the retrieval model 6.6\% of its candidate tubelets.
For tracking and reconstruction, we sample the budget at each training step, so one model serves any budget in its training range; we evaluate both at 12.5\%.
The world action models have no cap: selection stops only at the quality gate.
On each benchmark task, every limited-budget baseline uses its own compressor to match the budget of~\method.

\paragraph[Efficiency metrics]{Efficiency metrics.}
The efficiency columns of \cref{tab:main} are reported for one reference setting that does not depend on the benchmark task: the Wan2.1-T2V-1.3B backbone at $832\times480$ with a 30\,s context of 138 latent frames, which is 215,280 tokens for dense attention.
\emph{Cache} is the size of the history keys and values that a method keeps by design to continue generating, over all 30 layers in bf16.
It is 39.7\,GB for dense attention.
Recurrent states are counted in fp32, and the text cross-attention cache, which all methods share, is left out.
\emph{Train} is the FLOPs of one training sample, forward and backward, that predicts a chunk of 3 latent frames after the context.
\emph{Infer.} is the FLOPs to generate one such chunk with a KV cache: one prefill of the context, the method's own selection or retrieval, and four denoising steps without classifier-free guidance.
Encoding pixels into latents is excluded for every method.
The inference-time pruning methods are charged the training cost of the dense-attention backbone that they prune.
FLOPs are counted from instrumented forward passes of each method's own implementation, with one multiply--add counted as two FLOPs.
We count all linear and convolution layers and, for attention, $4d$ FLOPs for every pair of query and key that the method attends to, where $d$ is the model width; elementwise operations are ignored.
A backward pass costs twice the forward pass for matrix products and 2.5 times for attention, and frozen modules count their forward pass only.
We run the count at the resolution of the reconstruction task, $256\times448$, and scale it to $832\times480$: the work per token grows with the ratio of tokens per latent frame, $s=1560/448$, and the work per attention pair with $s^2$.
Pairs that involve the target are also scaled by the ratio of target lengths, $\tau=3/15$, once for each target token in the pair.
This scaling is exact for dense attention and for every mask defined per latent frame; only for VSA is it approximate, about 8\% too high per denoising step.

\subsection{World Action Model}

\paragraph[RoboMME]{RoboMME.}
We fine-tune the Cosmos~3 Nano policy on the public RoboMME training set with teacher forcing and an action chunk of 32.
We recaption some of the instructions and apply in-dataset augmentation, but collect no new episodes.
Training takes 20k steps on 32 GB300 GPUs, with a global batch of 1024 and a weight decay of 0.05.
The learning rate is warmed up over 500 steps to $10^{-5}$ for the backbone and $5\times10^{-5}$ for the action heads, and then decays linearly to zero.
\cref{tab:robomme_full} compares with the full public leaderboard; our result is the mean of three evaluation runs,~$71.25 \pm 0.5$.

\paragraph[In-context learning task]{In-context learning task.}
The scenes run in Isaac Sim with a Franka Panda arm and a Robotiq 2F-85 gripper, controlled in end-effector space at 15\,Hz.
The policy sees a wrist view above two shoulder views at 15\,fps.
Scenes are drawn from 3 rooms, 12 object families, 7 materials, and 5 target styles in 10 colors.
The target lies 10--27\,cm from the object, and a push is a hit when the object comes to rest inside it.
Four parameters stay hidden: the mass of the object, 50\,g--1\,kg, its friction, 0.012--0.05 and independent of the visible material, an execution speed gain of 0.75--1.4, and a heading offset of $\pm6$--$14^\circ$.
The model sees only the videos and commands of its earlier attempts, and a push that ignores them hits only about 7\% of the time.
Each training scene holds 8 attempts: 1--5 exploration pushes that are planned to miss, then pushes of a teacher that knows the hidden parameters.
A training sample takes the best teacher hit as its target and failed attempts before it, in order, as its history.
We train on 11,489 scenes, of which 1,880 hold 18 attempts for longer histories.
We evaluate in closed loop on 96 scenes with novel objects and surfaces: every generated push is executed in the simulator and appended to the history.
\cref{fig:supp_icl} shows four of these scenes.
\providecommand{\iqcolor}{}%
\ifdefined\qualw\else\newlength{\qualw}\fi
\definecolor{iclmiss}{RGB}{197,34,31}%
\definecolor{iclhit}{RGB}{24,128,56}
\newcommand{\iqcell}[5]{%
  \begin{tikzpicture}[baseline=(im.center), inner sep=0pt, outer sep=0pt]
    \node[anchor=south west] (im) at (0,0) {\includegraphics[width=\qualw]{figure/supp_icl/#1.jpg}};
    \begin{scope}[x={(im.south east)}, y={(im.north west)}]
      \clip (0,0) rectangle (1,1);
      \draw[black, line width=1.1pt] (#4) circle[radius=3.2pt];
      \draw[white, line width=0.55pt] (#4) circle[radius=3.2pt];
      \fill[black] (#5) circle[radius=1.3pt];
      \fill[white] (#5) circle[radius=0.85pt];
    \end{scope}
    \draw[#2, line width=1.4pt] ([shift={(0.7pt,0.7pt)}]im.south west) rectangle ([shift={(-0.7pt,-0.7pt)}]im.north east);
    \node[anchor=north east, fill=#2, text=white, inner sep=1.6pt, font=\scriptsize] at (im.north east) {#3};
  \end{tikzpicture}}

\begin{figure*}[t]
  \centering
  \scriptsize\iqcolor
  \setlength{\tabcolsep}{0.75pt}%
  \renewcommand{\arraystretch}{0.5}%
  \setlength{\qualw}{\dimexpr(\linewidth-14pt-12\tabcolsep)/6\relax}%
  \begin{tabular}{@{}ccccccc@{}}
    & Attempt 0 & Attempt 1 & Attempt 2 & Attempt 3 & Attempt 4 & Attempt 5 \\ \noalign{\vskip 2pt}
    \makebox[14pt][c]{\rotatebox[origin=c]{90}{Small cube}} & \iqcell{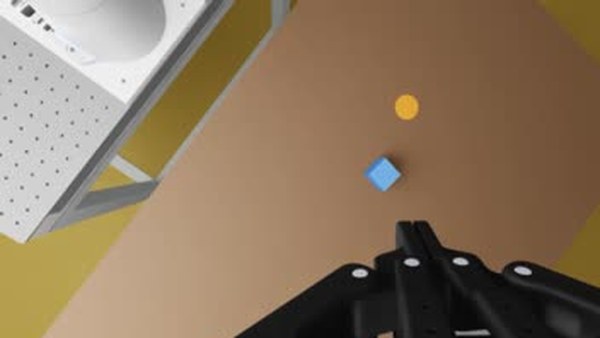}{iclmiss}{miss, 12.9\,cm}{0.680,0.690}{0.639,0.492} & \iqcell{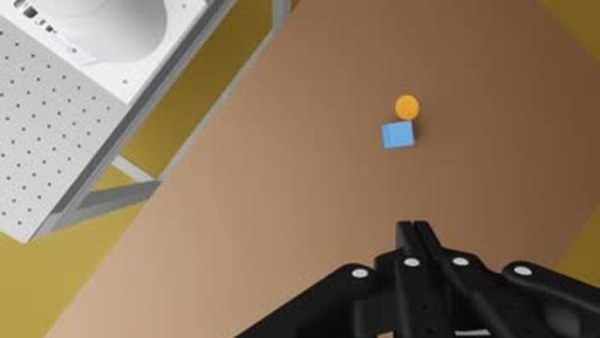}{iclmiss}{miss, 5.5\,cm}{0.680,0.690}{0.664,0.605} & \iqcell{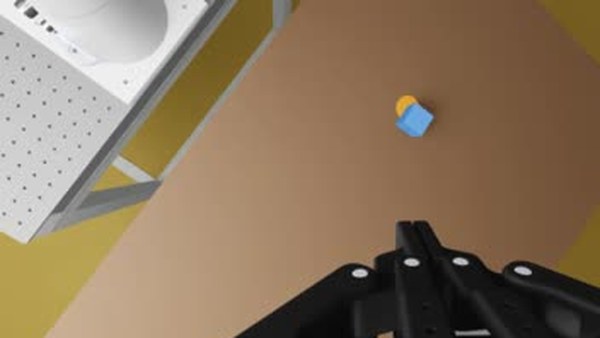}{iclmiss}{miss, 2.4\,cm}{0.680,0.690}{0.692,0.650} & \iqcell{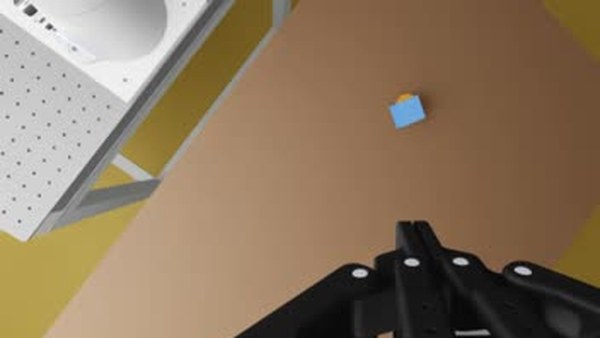}{iclhit}{hit, 1.5\,cm}{0.680,0.690}{0.680,0.674} &  &  \\ \noalign{\vskip 1.5pt}
    \makebox[14pt][c]{\rotatebox[origin=c]{90}{Puck}} & \iqcell{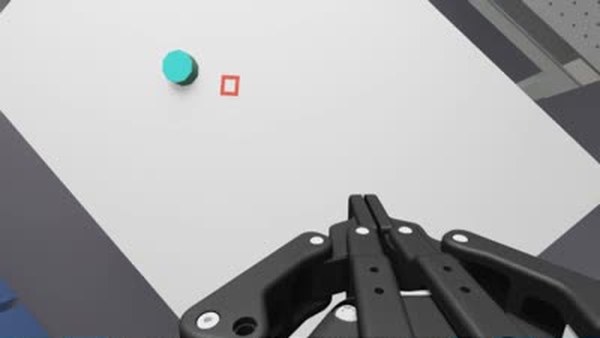}{iclmiss}{miss, 9.3\,cm}{0.383,0.754}{0.299,0.795} & \iqcell{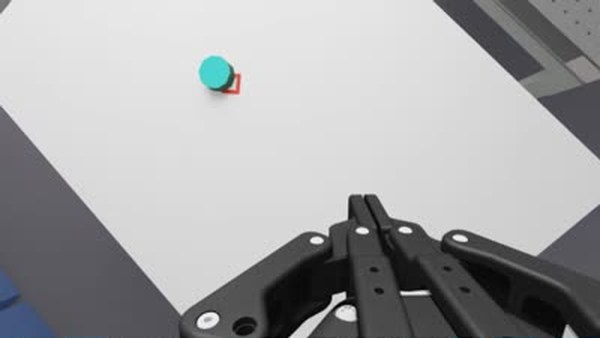}{iclmiss}{miss, 2.6\,cm}{0.383,0.754}{0.361,0.778} & \iqcell{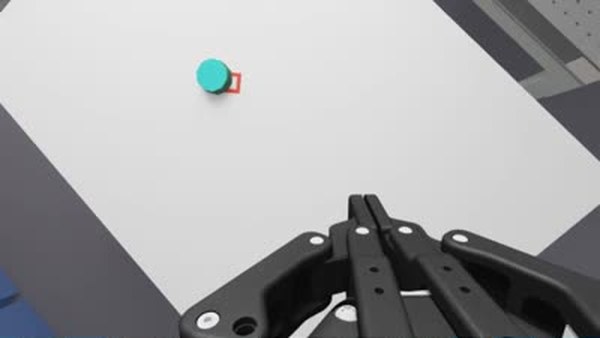}{iclmiss}{miss, 2.8\,cm}{0.383,0.754}{0.357,0.769} & \iqcell{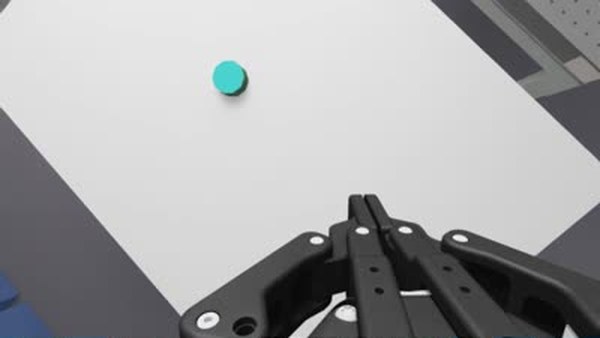}{iclhit}{hit, 0.7\,cm}{0.383,0.754}{0.383,0.763} &  &  \\ \noalign{\vskip 1.5pt}
    \makebox[14pt][c]{\rotatebox[origin=c]{90}{Can}} & \iqcell{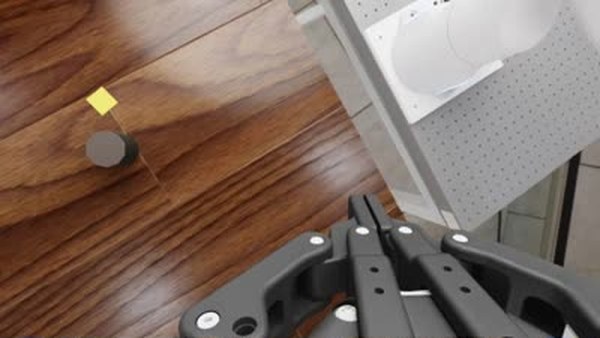}{iclmiss}{miss, 8.2\,cm}{0.179,0.704}{0.190,0.546} & \iqcell{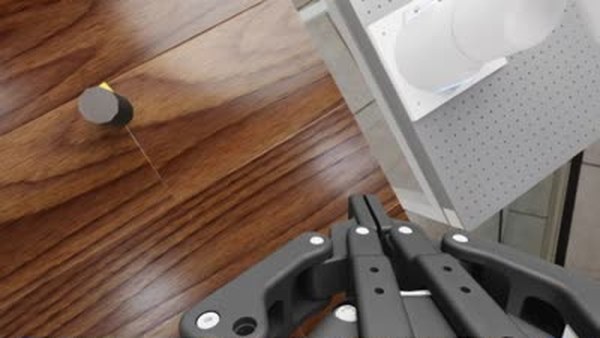}{iclmiss}{miss, 2.8\,cm}{0.179,0.704}{0.181,0.663} & \iqcell{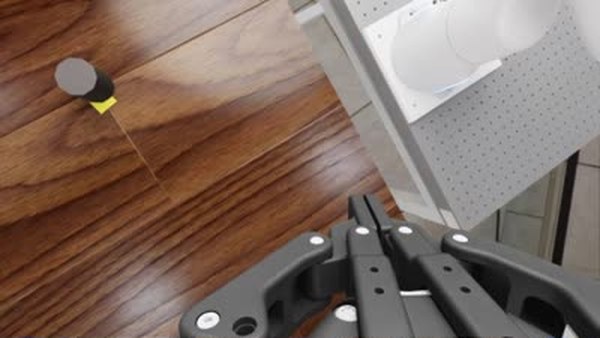}{iclmiss}{miss, 2.1\,cm}{0.179,0.704}{0.137,0.769} & \iqcell{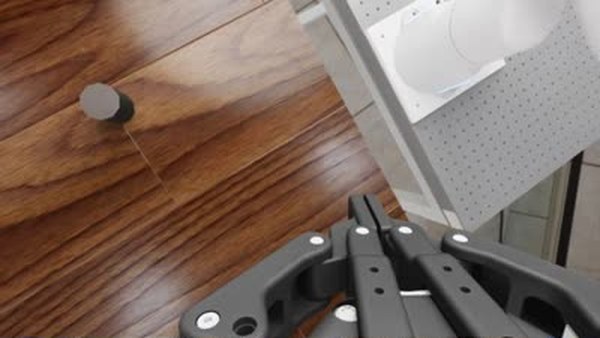}{iclmiss}{miss, 2.1\,cm}{0.179,0.704}{0.186,0.672} & \iqcell{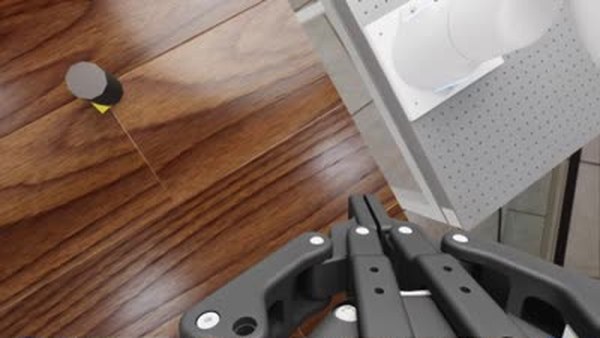}{iclhit}{hit, 1.5\,cm}{0.179,0.704}{0.158,0.747} &  \\ \noalign{\vskip 1.5pt}
    \makebox[14pt][c]{\rotatebox[origin=c]{90}{Long bar}} & \iqcell{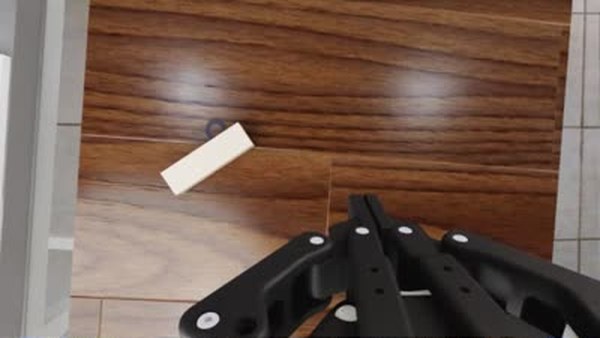}{iclmiss}{miss, 4.1\,cm}{0.343,0.623}{0.347,0.534} & \iqcell{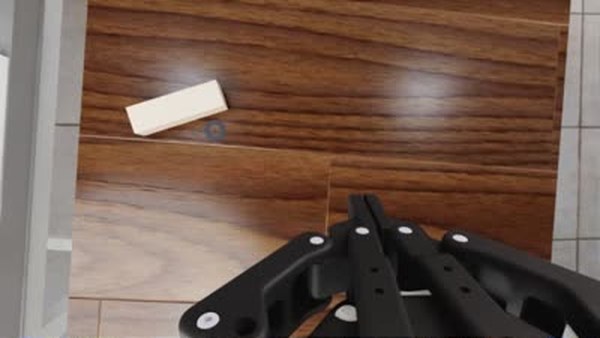}{iclmiss}{miss, 5.3\,cm}{0.343,0.623}{0.293,0.679} & \iqcell{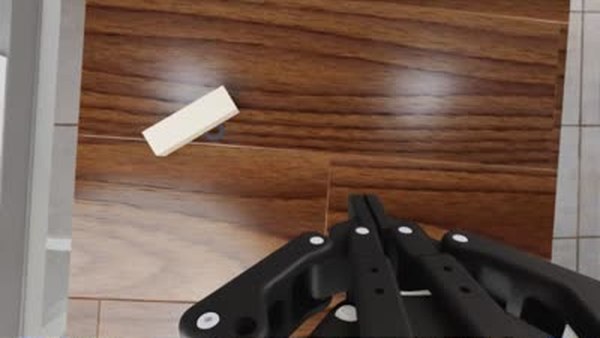}{iclmiss}{miss, 2.7\,cm}{0.343,0.623}{0.316,0.640} & \iqcell{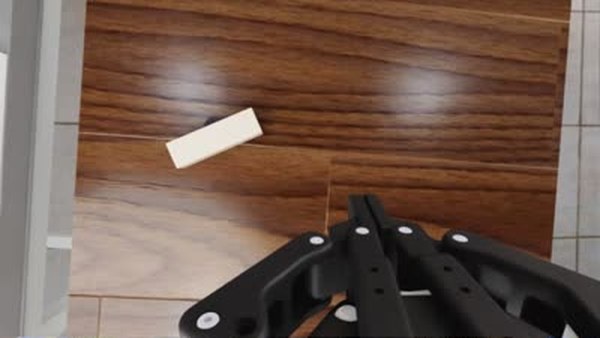}{iclmiss}{miss, 1.7\,cm}{0.343,0.623}{0.358,0.593} & \iqcell{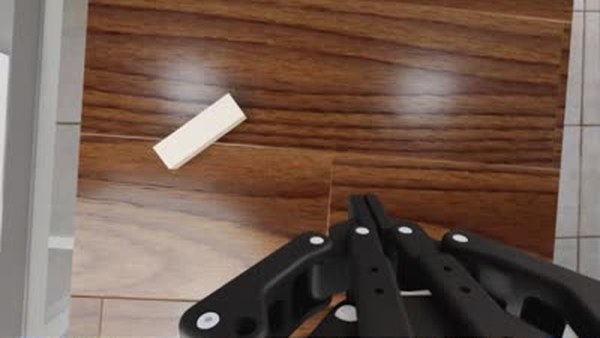}{iclmiss}{miss, 1.8\,cm}{0.343,0.623}{0.332,0.610} & \iqcell{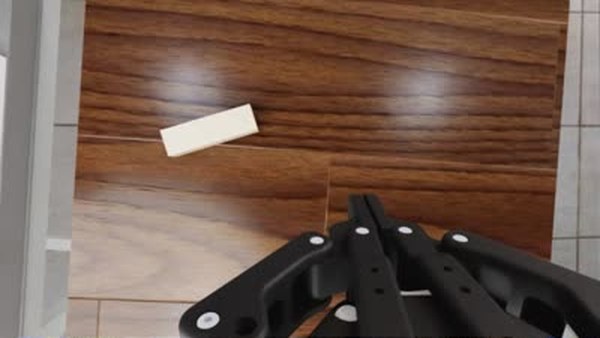}{iclhit}{hit, 0.3\,cm}{0.343,0.623}{0.350,0.617}
  \end{tabular}
  \caption{\iqcolor\textbf{In-context learning with \method on unseen test scenes.} Each row is one scene and shows the wrist view at the end of every attempt, with the final distance to the target. The circle marks the target and the dot the center of the object. The policy sees all earlier attempts and corrects its push until the object stops inside the target.}
  \label{fig:supp_icl}
\end{figure*}

\paragraph[In-context learning policy]{In-context learning policy.}
We fine-tune Cosmos3-Nano-Policy-DROID (16B)~\cite{nvidia2026cosmos3} with causal SFT to generate the next push from the videos and commands of the earlier attempts.
One latent frame of the start state follows the history, and only the next push is noised and supervised, with an action weight of 10.
The video and commands of an attempt form one block, which attends to the text, the earlier blocks and itself.
With dense memory, an attempt costs 4,760 tokens.
\method keeps its first and last latent frames dense and replaces the rest with about 320 tubelets of 32 to 320 pixels, selected at a quality gate of 28\,dB.
This takes about 1.0k tokens per attempt, 4.7$\times$ fewer.
We train on 32 GB300 GPUs with a global batch of 64, weight decay 0.05 and gradient clipping at 1.0.
The learning rate is warmed up over 100 steps and then decays linearly to a tenth of its peak.
Histories hold up to 16 attempts, and in 10\% of the samples one of them is an earlier success.

\begin{table}[t]
  \centering
  \footnotesize
  \caption{\textbf{Autoregressive MiniMax-H3 with codec memory.} Training settings: stage 1 trains the codec memory with teacher forcing, and stage 2 distills it into a 4-step student. Both stages use 32 GPUs with one 15\,s clip per GPU.}
  \label{tab:h3_training}
  \begin{tabular}{@{}p{52pt}@{\hspace{6pt}}>{\raggedright\arraybackslash}p{\dimexpr(\linewidth-64pt)/2\relax}@{\hspace{6pt}}>{\raggedright\arraybackslash}p{\dimexpr(\linewidth-64pt)/2\relax}@{}}
    \toprule
    & \textbf{Stage 1} & \textbf{Stage 2} \\
    \midrule
    Initialization & dense causal H3 & stage 1 \\
    Objective & denoising with teacher forcing & PDD, distribution matching and adversarial losses \\
    History & real clip; Resampling Forcing on 50\% & own rollout; real clip and 2 own chunks on 50\% \\
    AdamW $\beta$ & (0, 0.999) & (0.9, 0.99) \\
    Weight decay & 0.01 & 0 for the student \\
    Learning rate & $2\times10^{-6}$ & $2\times10^{-6}$ \\
    Iterations & 5,000 & 1,500, with 300 student updates \\
    EMA decay & 0.999 & 0.99 \\
    \bottomrule
  \end{tabular}
\end{table}

\subsection{Text-to-Video Generation}

\paragraph[MiniMax-H3 with codec memory]{MiniMax-H3 with codec memory.}
MiniMax-H3~\cite{minimax2026h3} is a 33B diffusion transformer that generates video and audio jointly, in chunks of 17 frames.
We train on about 345k internal synthetic clips of 15\,s at $1024\times576$ and 24\,fps, starting from a block-causal H3 with dense attention.
With codec memory, chunk $q$ attends to the caption, the first chunk as the sink, chunk $q-1$, the audio of all earlier chunks, and the codec memory of chunks $1$ to $q-2$.
The codec runs on frames downsampled to $512\times288$ and keeps at most 14 tubelets per window.
A chunk is one frame followed by four 4-frame windows, matching its five latents.
The first frame belongs to no window, so no tubelets are selected in it, and its latent is cropped and pooled at the boxes selected in the first window.
This turns the 2,880 video tokens of a chunk into at most 280 codec tokens.
We train in two stages, with the settings of \cref{tab:h3_training}.
We first fine-tune the dense model with codec memory under teacher forcing, with guidance-free training~\cite{chen2025gft} and Resampling Forcing~\cite{guo2025_resampling_forcing}.
We then distill it into a 4-step student with causal parallel decoding distillation (PDD)~\cite{shaul2026pdd}, a distribution matching loss~\cite{yin2024improved} and an adversarial loss.
The student selects tubelets from its own decoded frames, as at inference, and Self Gradient Forcing~\cite{zhuang2026sgf} lets the gradient reach what a chunk writes into the memory.

\paragraph[Extrapolation to 60 s]{Extrapolation to 60\,s.}
The model is trained on 15\,s videos and has a 15\,s memory.
We extrapolate it to 60\,s: the student generates 85 chunks, or 59.7\,s, in 4 steps each.
Each finished chunk is decoded, and the codec selects its tubelets.
Once 21 chunks are generated, the model keeps the sink and the latest 17 to 19 chunks, as in Infinity-RoPE~\cite{yesiltepe2026infinity}, and recomputes their keys and values, so that the positions stay within those of a 15\,s clip.
We also apply Infinity-RoPE to the baselines.
At each of the four caption switches, the sink and the latest five chunks are recomputed under the new caption.
A 60\,s video takes 211\,s on one GB300 GPU.

\section{Additional Results}
\label{sec:suppl:results}

\begin{table}[t]
  \centering
  \footnotesize
  \setlength{\tabcolsep}{2.2pt}
  \caption{\textbf{Full public RoboMME~\cite{dai2026robomme} leaderboard.} Success rate (\%) on the 16 test tasks with 50 episodes each, averaged over the Counting, Permanence, Reference and Imitation suites and over all tasks (Avg.). Fast-WAM, LingBot-VA and RTP results are from RTP~\cite{liu2026rtp}. [Citations for the vision-language-action entries.]}
  \label{tab:robomme_full}
  \begin{tabular}{lccccc}
    \toprule
    \textbf{Method} & Count.$\uparrow$ & Perm.$\uparrow$ & Ref.$\uparrow$ & Imit.$\uparrow$ & Avg.$\uparrow$ \\
    \midrule
    \band{6}{Vision-language-action models}
    $\pi_{0.5}$ & 28.8 & 17.0 & 17.2 & 8.8 & 17.9 \\
    FrameSamp+Modul & 65.2 & 25.1 & 36.3 & 51.4 & 44.5 \\
    MemER & 48.8 & 53.2 & 38.0 & 29.5 & 42.4 \\
    T$^2$Mem & \third{78.2} & 49.2 & 38.7 & \third{61.3} & 56.8 \\
    PonderPounce & 74.7 & \third{62.8} & \second{72.2} & 33.7 & \third{60.8} \\
    SimpleMemVLA & \first{91.5} & \first{96.0} & \first{82.5} & \first{83.0} & \first{88.3} \\
    \hdashline
    \band{6}{World-action models}
    Fast-WAM~\cite{yuan2026fastwam} & -- & -- & -- & -- & 11.3 \\
    LingBot-VA~\cite{li2026lingbotva} (dense history) & -- & -- & -- & -- & 33.5 \\
    LingBot-VA~\cite{li2026lingbotva} (time-aware) & 27.5 & 42.5 & 37.0 & 54.5 & 40.4 \\
    RTP~\cite{liu2026rtp} & 33.5 & 51.5 & 47.5 & 62.0 & 48.6 \\
    Cosmos~3~\cite{nvidia2026cosmos3} (keyframes) & 10.0 & 22.5 & 37.5 & 45.0 & 28.8 \\
    \textbf{\ours} & \second{88.5} & \second{63.8} & \third{52.2} & \second{80.5} & \second{71.3} \\
    \bottomrule
  \end{tabular}
\end{table}

\begin{table}[t]
  \centering
  \small
  \setlength{\tabcolsep}{7.92pt}
  \caption{\textbf{VBench-Long~\cite{huang2024vbench} scores per segment.} Three causal Wan2.1-T2V-14B variants on each 5\,s segment of 15\,s videos; higher is better.}
  \label{tab:t2v_long}
  \begin{tabular}{lcccc}
    \toprule
    \textbf{Model} & Temp. & Visual & Text & Subj. \\
    \midrule
    \band{5}{0--5\,s}
    Dense attention & \first{91.14} & \first{64.84} & \first{27.36} & \second{94.45} \\
    No-codec twin & 89.85 & 64.40 & \second{26.73} & 93.73 \\
    \textbf{\ours} & \second{91.04} & \second{64.75} & 26.45 & \first{94.73} \\
    \hdashline
    \band{5}{5--10\,s}
    Dense attention & \second{89.43} & \second{63.22} & \first{26.54} & 91.74 \\
    No-codec twin & 89.36 & 62.90 & \second{26.24} & \second{92.29} \\
    \textbf{\ours} & \first{89.66} & \first{63.38} & 25.82 & \first{93.93} \\
    \hdashline
    \band{5}{10--15\,s}
    Dense attention & 87.81 & \first{62.43} & \second{25.62} & 91.77 \\
    No-codec twin & \second{88.88} & 61.55 & \first{25.94} & \second{91.85} \\
    \textbf{\ours} & \first{89.41} & \second{61.81} & 25.28 & \first{92.71} \\
    \bottomrule
  \end{tabular}
\end{table}

\begin{table}[!t]
  \centering
  \small
  \setlength{\tabcolsep}{21.03pt}
  \caption{\textbf{Ablation of target-aware pruning} on the reconstruction task. Target-agnostic pruning uses the context cameras alone.}
  \label{tab:camera_retrieval}
  \begin{tabular}{lcc}
    \toprule
    \textbf{Variant} & PSNR$\uparrow$ & LPIPS$\downarrow$ \\
    \midrule
    Target-agnostic & 19.64 & 0.295 \\
    \textbf{Target-aware} & \first{19.97} & \first{0.276} \\
    \bottomrule
  \end{tabular}
\end{table}
\begin{table*}[t]
  \centering
  \small
  \setlength{\tabcolsep}{4.69pt}
  \caption{\textbf{VLM judge on 60\,s audio-video generation with MiniMax-H3} (64 prompts). Speech: seconds of speech per video. English: share of the speech that is intelligible English. Lines heard: share of the 509 scripted lines found in the transcript. Repeats: share of the English speech after 15\,s that repeats an earlier utterance. The video scores are from 1 to 5, averaged over the prompts; a drift score of 5 means no drift. Strong drift: prompts with a drift score of 2 or less.}
  \label{tab:vlm}
  \begin{tabular}{lccccccccc}
    \toprule
    \rule{0pt}{2.9ex}\multirow{2}{*}{\textbf{Method}} & \multicolumn{4}{c}{Speech transcription, from the audio track alone} & \multicolumn{5}{c}{Video judge, without sound} \\
    \cmidrule(lr){2-5} \cmidrule(lr){6-10}
    \rule[-1.2ex]{0pt}{3.4ex}& Speech (s) & English (\%)$\uparrow$ & \shortstack{Lines\\heard (\%)$\uparrow$} & Repeats (\%)$\downarrow$ & \shortstack{Prompt\\following$\uparrow$} & Drift$\uparrow$ & \shortstack{Visual\\quality$\uparrow$} & Dynamics$\uparrow$ & \shortstack{Strong\\drift$\downarrow$} \\
    \midrule
    MosaiChunk & 15.0 & 70 & 31 & \first{25} & 2.03 & 2.70 & 3.34 & 2.78 & 26/64 \\
    RAVEN & 13.5 & 75 & 25 & 28 & 2.01 & 2.59 & 3.34 & 2.81 & 32/64 \\
    \textbf{\ours} & 35.6 & \first{79} & \first{96} & 42 & \first{3.38} & \first{3.21} & \first{3.41} & \first{3.62} & \first{2/64} \\
    \bottomrule
  \end{tabular}
\end{table*}

\renewcommand{\dblfloatpagefraction}{0.6}
\begin{figure}[t]
  \centering
  \includegraphics[width=\linewidth]{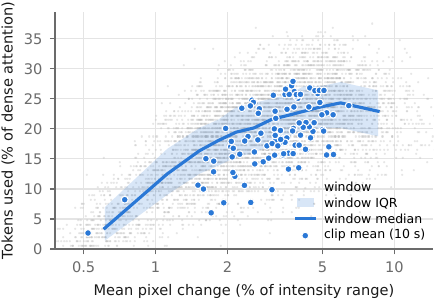}
  \caption{\textbf{Token use adapts to video content.} Tokens used by our codec (as a percentage of dense attention, with no budget cap) against mean pixel change, on 100 egocentric clips of 10\,s. Gray dots are individual 4-frame windows; the line and band show their median and middle 50\%; blue dots are clip averages. Token use rises from about 3\% for near-static content to about 24\% for fast-changing content.}
  \label{fig:adaptivity}
\end{figure}

\providecommand{\sqcolor}{}%
\ifdefined\qualw\else\newlength{\qualw}\fi

\begin{figure*}[p]
  \centering
  \scriptsize\sqcolor
  \setlength{\tabcolsep}{0.5pt}%
  \renewcommand{\arraystretch}{0.5}%
  \setlength{\qualw}{\dimexpr(\linewidth-14\tabcolsep-2pt)/8\relax}%
  \newcommand{\rimg}[1]{\includegraphics[width=\qualw]{figure/supp_qual/ret#1.jpg}}%
  \newcommand{\rlabels}{Dense attention\textsuperscript{\dag} & VSA\textsuperscript{\dag} & FramePack & Helios & MemLearner & MosaiChunk & \textbf{\ours} & Ground truth}%
  \begin{tabular}{@{}cccccccc@{}}
    \multicolumn{8}{@{}l@{}}{\textbf{Example 1}: the watermarked segment ended 9\,s before generation} \\[2pt]
    \rimg{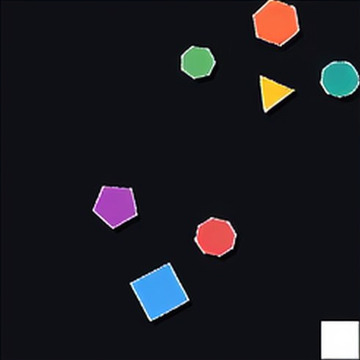} & \rimg{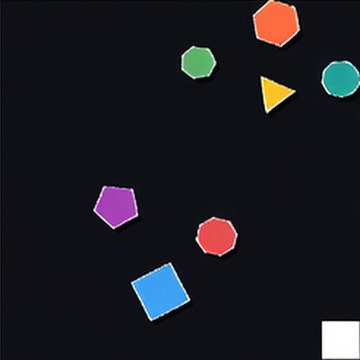} & \rimg{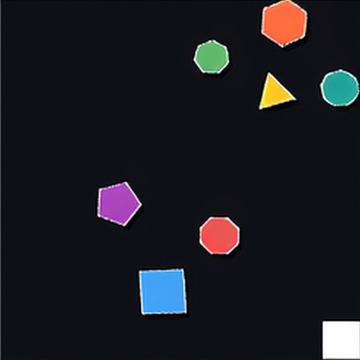} & \rimg{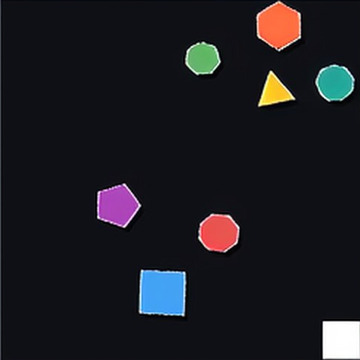} & \rimg{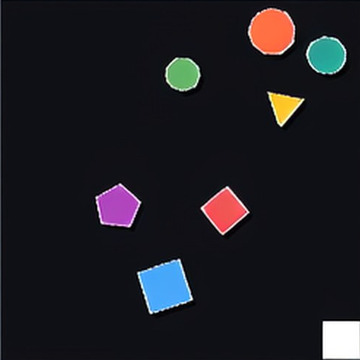} & \rimg{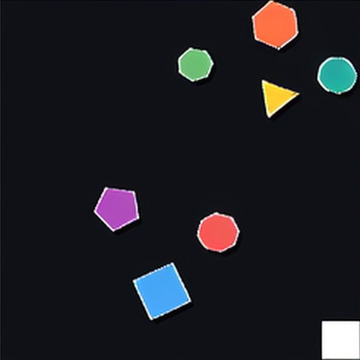} & \rimg{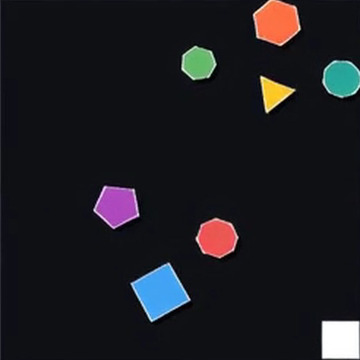} & \rimg{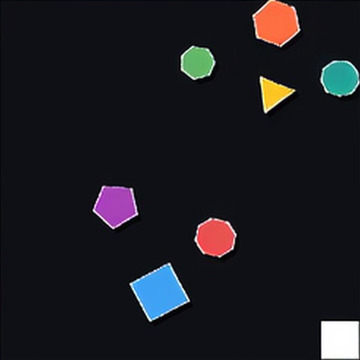} \\
    \rimg{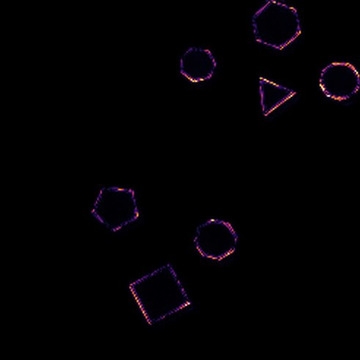} & \rimg{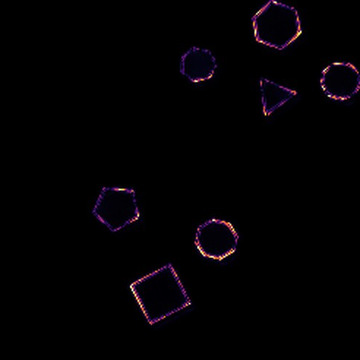} & \rimg{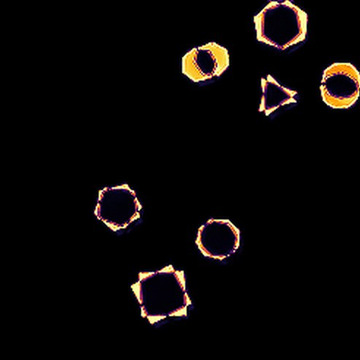} & \rimg{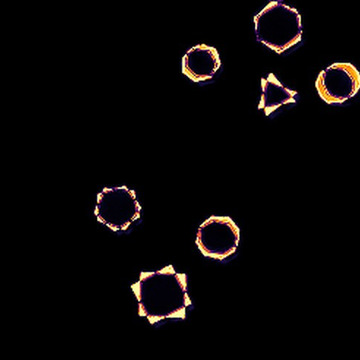} & \rimg{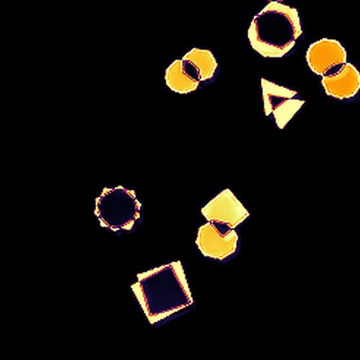} & \rimg{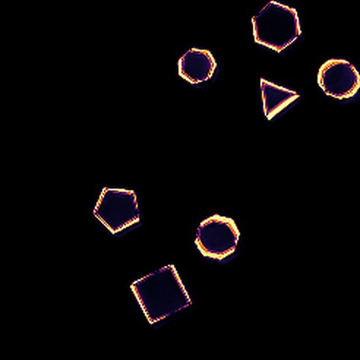} & \rimg{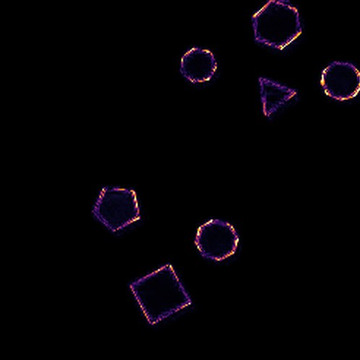} & \\[1pt]
    \rlabels \\[12pt]
    \multicolumn{8}{@{}l@{}}{\textbf{Example 2}: the watermarked segment ended 24\,s before generation} \\[2pt]
    \rimg{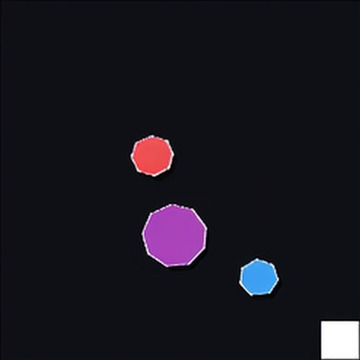} & \rimg{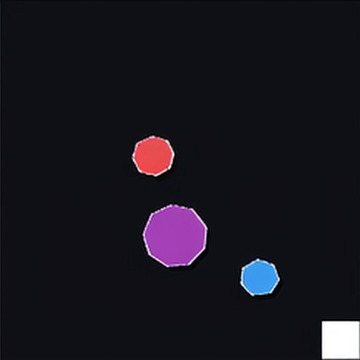} & \rimg{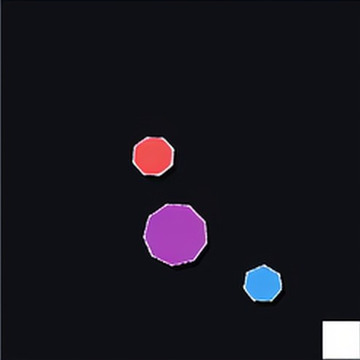} & \rimg{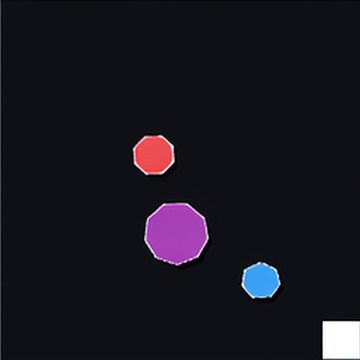} & \rimg{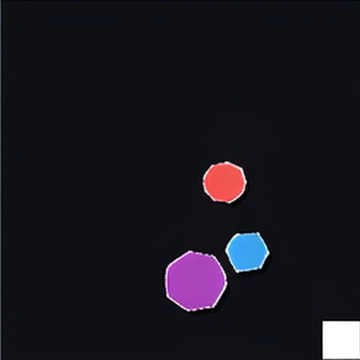} & \rimg{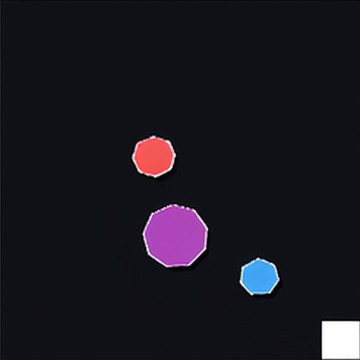} & \rimg{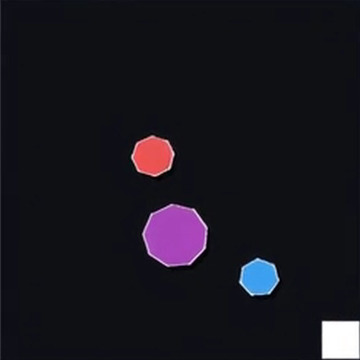} & \rimg{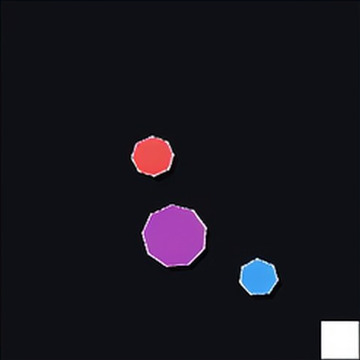} \\
    \rimg{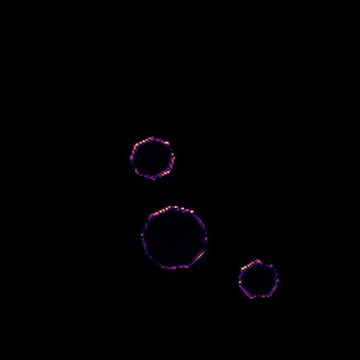} & \rimg{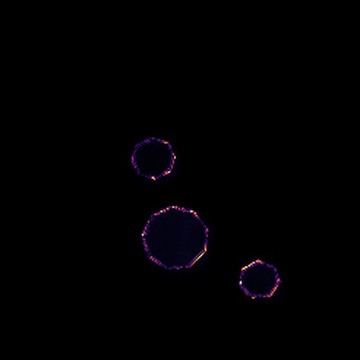} & \rimg{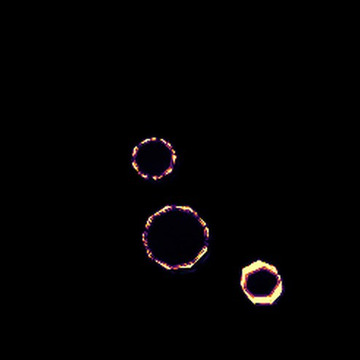} & \rimg{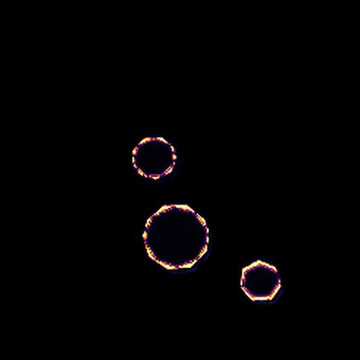} & \rimg{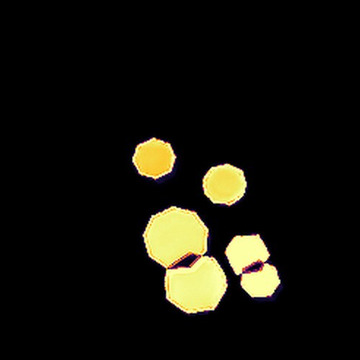} & \rimg{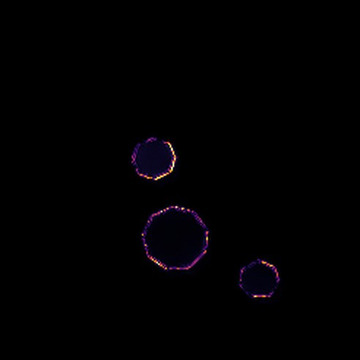} & \rimg{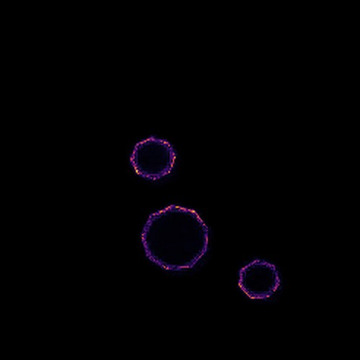} & \\[1pt]
    \rlabels \\[12pt]
    \multicolumn{8}{@{}l@{}}{\textbf{Example 3}: the watermarked segment ended 41\,s before generation} \\[2pt]
    \rimg{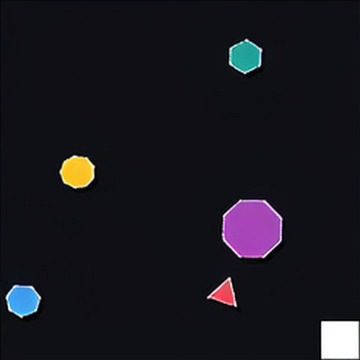} & \rimg{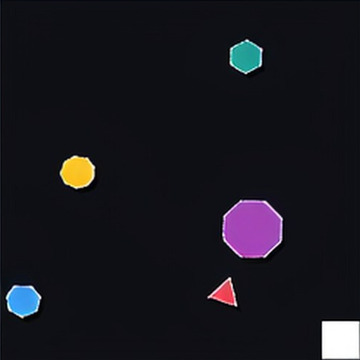} & \rimg{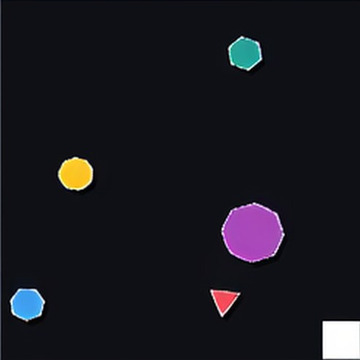} & \rimg{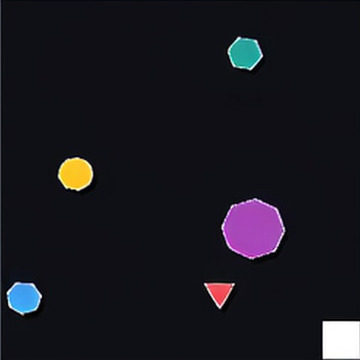} & \rimg{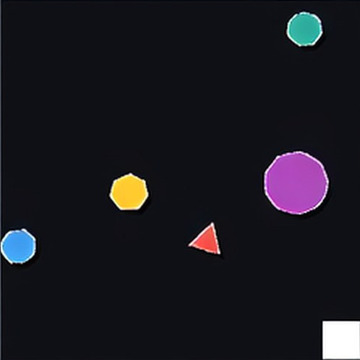} & \rimg{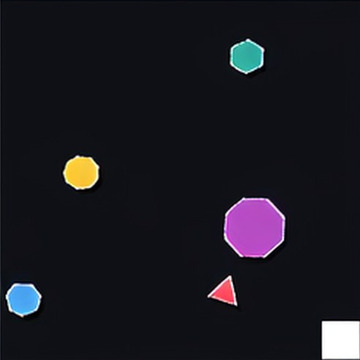} & \rimg{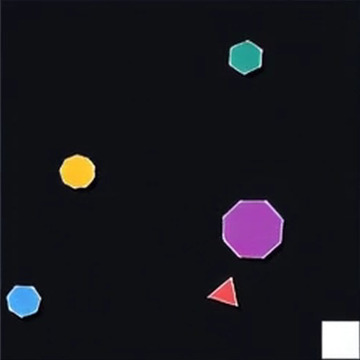} & \rimg{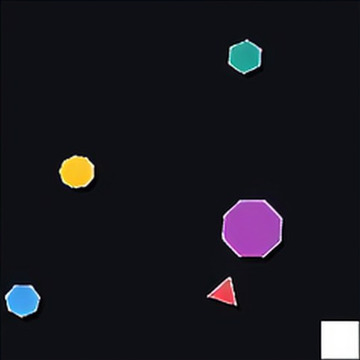} \\
    \rimg{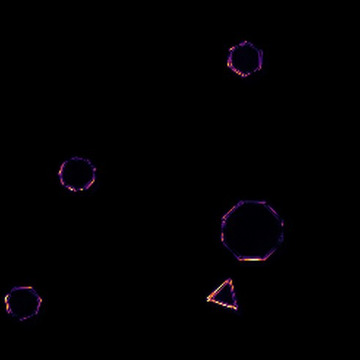} & \rimg{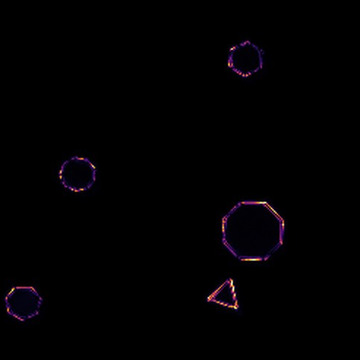} & \rimg{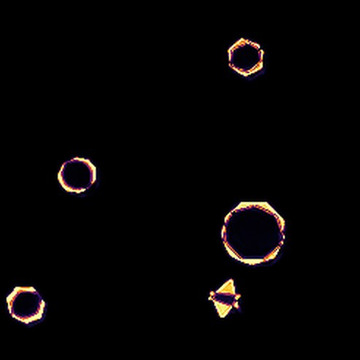} & \rimg{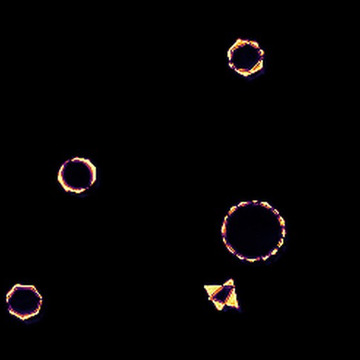} & \rimg{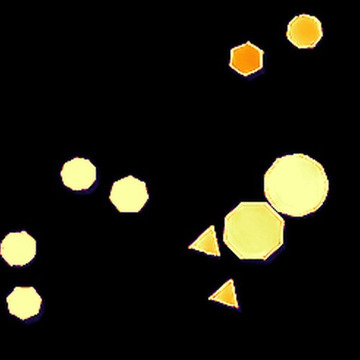} & \rimg{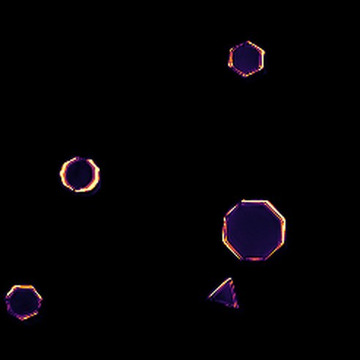} & \rimg{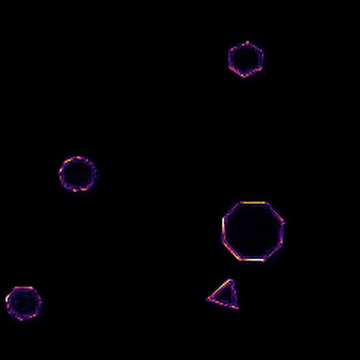} & \\[1pt]
    \rlabels
  \end{tabular}
  \caption{\sqcolor\textbf{Additional retrieval examples.} Three held-out clips whose watermarked segment ended 9, 24 and 41\,s before generation. For every method, the top row shows one generated frame of that segment and the bottom row its absolute error on the polygons, where brighter is larger. At every delay, \method places the polygons as dense attention does, while FramePack and Helios misplace them and MemLearner loses the segment. \textsuperscript{\dag}Unlimited memory budget.}
  \label{fig:supp_retrieval}
\end{figure*}

\begin{figure*}[p]
  \centering
  \scriptsize\sqcolor
  \setlength{\tabcolsep}{0.5pt}%
  \renewcommand{\arraystretch}{0.5}%
  \setlength{\qualw}{\dimexpr(\linewidth-6\tabcolsep-2pt)/4\relax}%
  \newcommand{\cimg}[1]{\includegraphics[width=\qualw]{figure/supp_qual/rec#1.jpg}}%
  \begin{tabular}{@{}cccc@{}}
    \multicolumn{4}{@{}l@{}}{\textbf{Example 1}: 30\,s of context} \\[2pt]
    \cimg{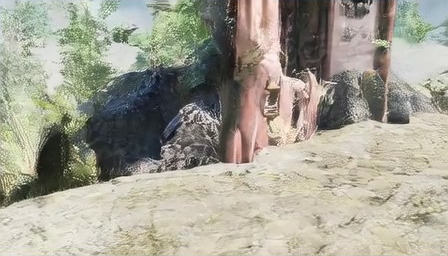} & \cimg{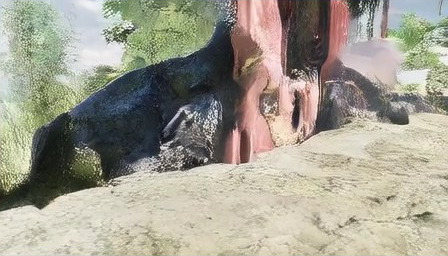} & \cimg{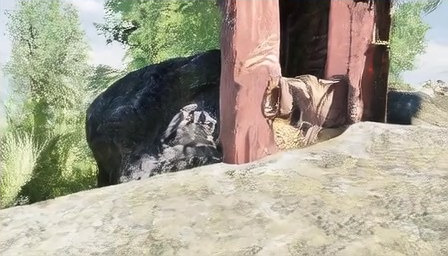} & \cimg{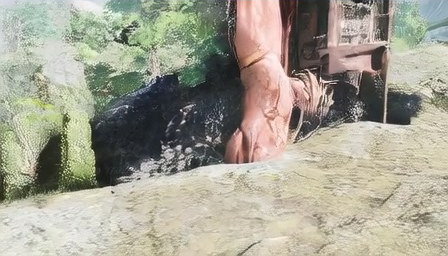} \\[1pt]
    Dense attention\textsuperscript{\dag} & VSA\textsuperscript{\dag} & FramePack & Helios \\[3pt]
    \cimg{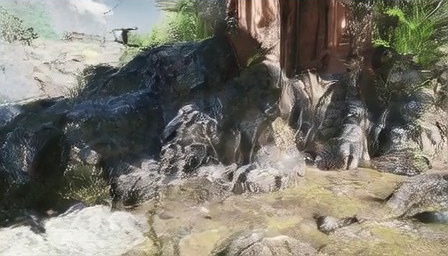} & \cimg{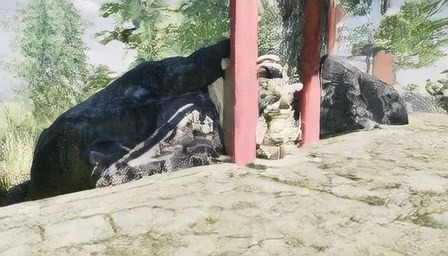} & \cimg{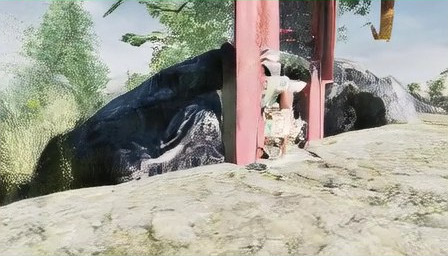} & \cimg{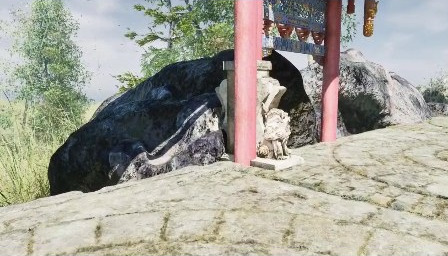} \\[1pt]
    MosaiChunk & MemLearner & \textbf{\ours} & Ground truth \\[8pt]
    \multicolumn{4}{@{}l@{}}{\textbf{Example 2}: 20\,s of context} \\[2pt]
    \cimg{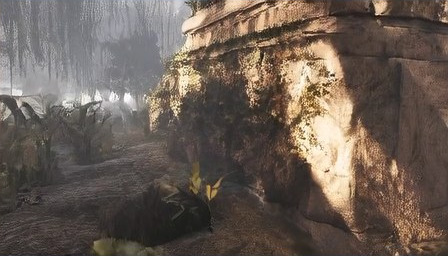} & \cimg{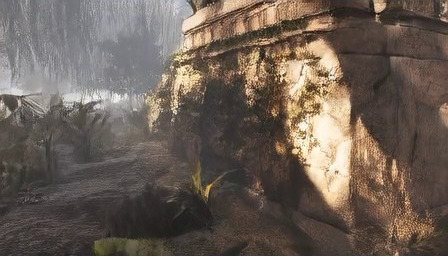} & \cimg{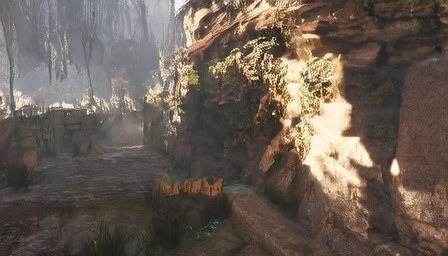} & \cimg{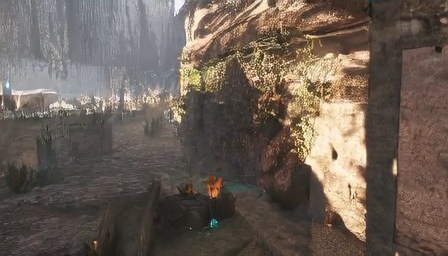} \\[1pt]
    Dense attention\textsuperscript{\dag} & VSA\textsuperscript{\dag} & FramePack & Helios \\[3pt]
    \cimg{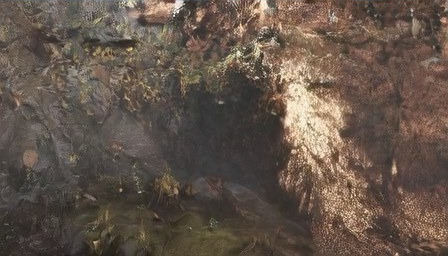} & \cimg{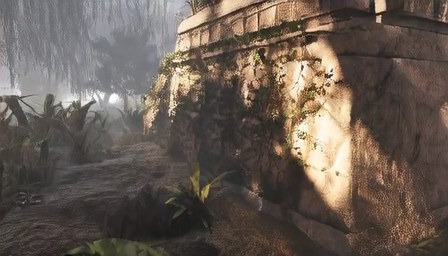} & \cimg{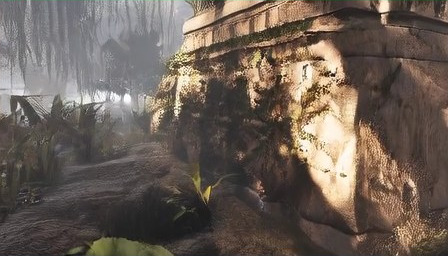} & \cimg{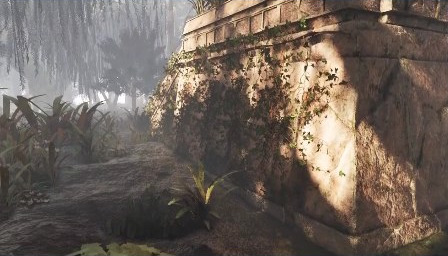} \\[1pt]
    MosaiChunk & MemLearner & \textbf{\ours} & Ground truth \\[8pt]
    \multicolumn{4}{@{}l@{}}{\textbf{Example 3}: 30\,s of context} \\[2pt]
    \cimg{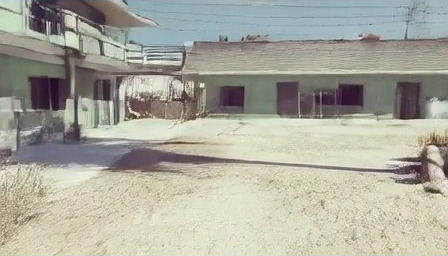} & \cimg{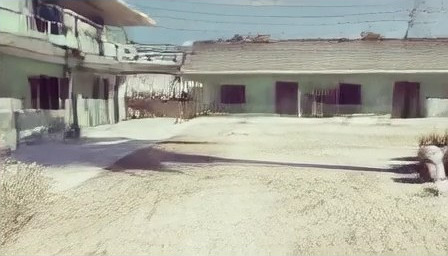} & \cimg{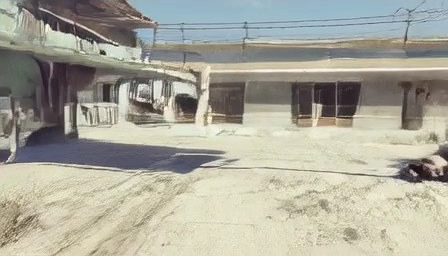} & \cimg{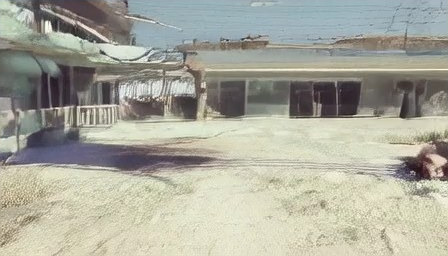} \\[1pt]
    Dense attention\textsuperscript{\dag} & VSA\textsuperscript{\dag} & FramePack & Helios \\[3pt]
    \cimg{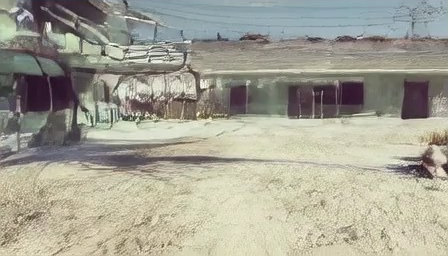} & \cimg{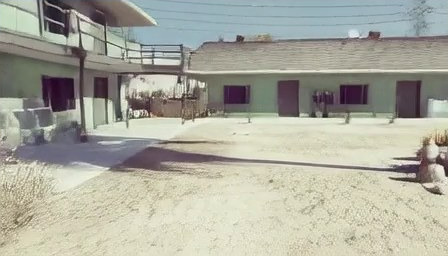} & \cimg{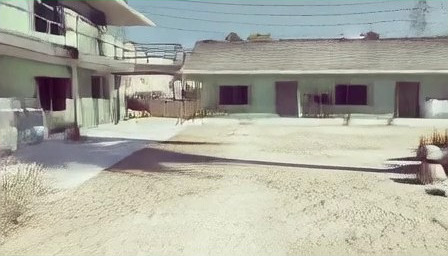} & \cimg{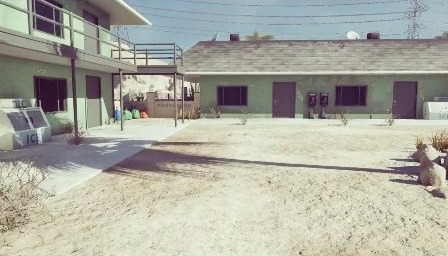} \\[1pt]
    MosaiChunk & MemLearner & \textbf{\ours} & Ground truth
  \end{tabular}
  \caption{\sqcolor\textbf{Additional reconstruction examples.} Three held-out clips with 30, 20 and 30\,s of context; each image is one frame of the revisited view, as a method renders it. \method and MemLearner stay close to the ground truth and keep the structures of the scene. FramePack and Helios distort them, and MosaiChunk drifts away from the target view in the first two clips. \textsuperscript{\dag}Unlimited memory budget.}
  \label{fig:supp_recon}
\end{figure*}

\providecommand{\hqcolor}{}%
\ifdefined\qualw\else\newlength{\qualw}\fi
\newcommand{\hqimg}[3]{\raisebox{-0.5\height}[\dimexpr0.5\height+0.6pt\relax][\dimexpr0.5\height+0.6pt\relax]{\includegraphics[width=\qualw]{figure/supp_h3/#1_#2_#3.jpg}}}
\newcommand{\hqrow}[3]{\makebox[15pt][c]{\rotatebox[origin=c]{90}{#3}} & \hqimg{#1}{#2}{1} & \hqimg{#1}{#2}{2} & \hqimg{#1}{#2}{3} & \hqimg{#1}{#2}{4} & \hqimg{#1}{#2}{5}}
\newcommand{\hqcap}[1]{\multicolumn{6}{@{}l@{}}{\parbox[b]{\dimexpr 15pt+5\qualw+10\tabcolsep\relax}{\textbf{Prompt (shortened):} #1}}}
\newcommand{\hqtimes}{& \textbf{(1)} 7.5\,s & \textbf{(2)} 20.2\,s & \textbf{(3)} 30.8\,s & \textbf{(4)} 41.4\,s & \textbf{(5)} 53.2\,s \\ \noalign{\vskip 1.5pt}}

\begin{figure*}[p]
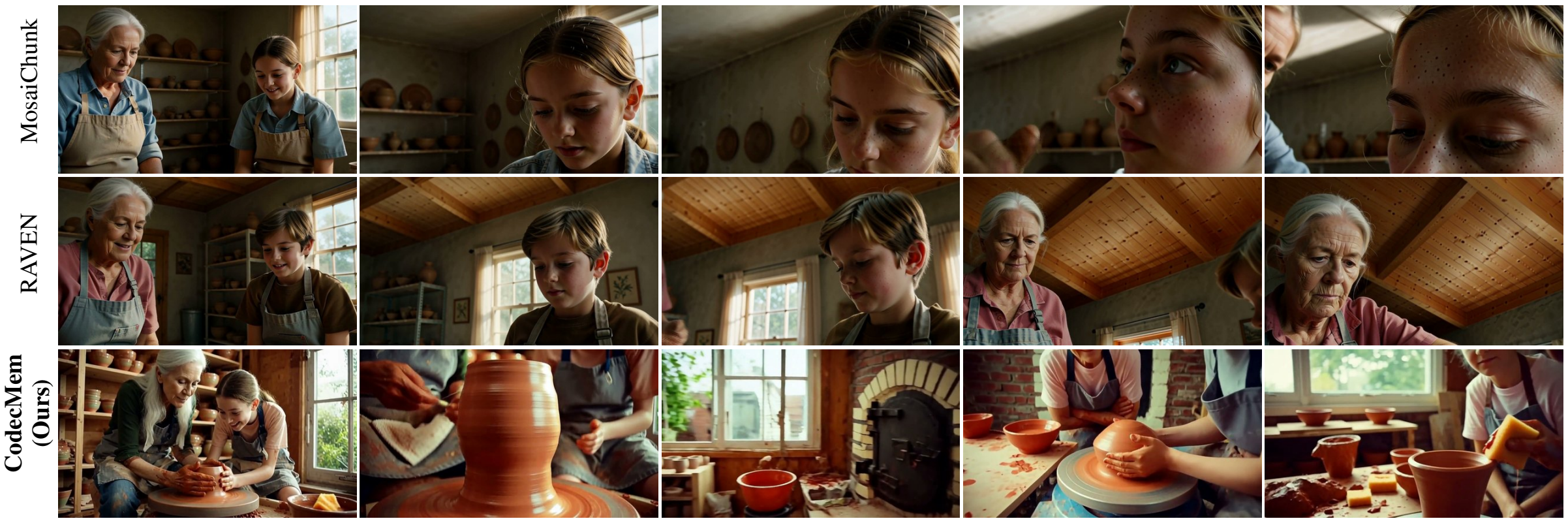

  \centering
  \scriptsize\hqcolor
  \setlength{\tabcolsep}{0.5pt}%
  \renewcommand{\arraystretch}{0.5}%
  \setlength{\qualw}{86pt}%
  \begin{tabular}{@{}cccccc@{}}
    \hqcap{A young teacher in a mustard sweater and a group of excited children stand around a papier-mache volcano in an elementary school classroom. \textbf{(1)}~The teacher pours vinegar into the crater, and red foam erupts. \textbf{(2)}~A boy pours again, the foam drips onto the floor, and the teacher writes ``dish soap'' on the whiteboard. \textbf{(3)}~With dish soap added, a tall tower of red foam rises out of the crater. \textbf{(4)}~A girl with braids measures the tower with a ruler, and it topples onto the sneakers of a boy with glasses. \textbf{(5)}~The children go to their desks and draw the experiment.} \\ \noalign{\vskip 3pt}
    \hqtimes
    \hqrow{classroom}{mosaichunk}{MosaiChunk} \\
    \hqrow{classroom}{raven}{RAVEN} \\
    \hqrow{classroom}{ours}{\shortstack{\textbf{\method}\\\textbf{(Ours)}}} \\ \noalign{\vskip 8pt}
    \hqcap{A rider in a brown leather jacket and a wide-brimmed hat rides a chestnut horse through a meadow below snowcapped mountains. \textbf{(1)}~They gallop across the meadow, and a herd of wild horses runs alongside. \textbf{(2)}~At sunset they ride down the slope and across a stream to a small lake where the herd grazes. \textbf{(3)}~A pale gray mare touches noses with the chestnut horse, and the rider lets it drink. \textbf{(4)}~The rider takes off the saddle under a lone pine and lights a campfire. \textbf{(5)}~At night the rider rests against the saddle by the fire as a full moon rises over the lake.} \\ \noalign{\vskip 3pt}
    \hqrow{horse}{mosaichunk}{MosaiChunk} \\
    \hqrow{horse}{raven}{RAVEN} \\
    \hqrow{horse}{ours}{\shortstack{\textbf{\method}\\\textbf{(Ours)}}} \\ \noalign{\vskip 8pt}
    \hqcap{An older potter with silver hair teaches a teenage student in a gray apron at the wheel of a sunlit pottery studio. \textbf{(1)}~The potter guides the student's hands, and the red clay rises into a first bowl. \textbf{(2)}~The student cuts the bowl from the wheel with a wire and lifts it onto a wooden board. \textbf{(3)}~The student sets the bowl on the drying rack by the window, near a brick kiln, and they return to the wheel with a fresh ball of clay. \textbf{(4)}~The student centers and opens the clay alone while the potter watches. \textbf{(5)}~The student shapes a small vase and smooths its rim with a sponge.} \\ \noalign{\vskip 3pt}
    \hqrow{pottery}{mosaichunk}{MosaiChunk} \\
    \hqrow{pottery}{raven}{RAVEN} \\
    \hqrow{pottery}{ours}{\shortstack{\textbf{\method}\\\textbf{(Ours)}}}
  \end{tabular}
  \caption{\hqcolor \textbf{60\,s videos generated with MiniMax-H3.} Above each example is its prompt, shortened to the setting and the events of its five captions. The frames are taken at 7.5, 20.2, 30.8, 41.4 and 53.2\,s, one within each caption. MosaiChunk and RAVEN drift to close-ups, the ceiling or the sky, or stay on one shot, while \method keeps the scene and follows the story.}
  \label{fig:supp_h3}
\end{figure*}

\begin{figure*}[p]\ContinuedFloat
  \centering
  \scriptsize\hqcolor
  \setlength{\tabcolsep}{0.5pt}%
  \renewcommand{\arraystretch}{0.5}%
  \setlength{\qualw}{86pt}%
  \begin{tabular}{@{}cccccc@{}}
    \hqcap{A woman with curly dark hair and a striped apron and a tall man with a beard in a blue shirt cook at a wooden island in a bright home kitchen. \textbf{(1)}~She kneads and cuts pasta dough while he cooks tomato sauce. \textbf{(2)}~They toss the pasta in the sauce and plate it, and he pours two glasses of red wine. \textbf{(3)}~They toast and eat side by side at the island. \textbf{(4)}~She brushes flour from his beard, he wipes his face with a dish towel, and they make strawberries with whipped cream. \textbf{(5)}~They eat dessert and then wash the dishes together at the sink.} \\ \noalign{\vskip 3pt}
    \hqtimes
    \hqrow{kitchen}{mosaichunk}{MosaiChunk} \\
    \hqrow{kitchen}{raven}{RAVEN} \\
    \hqrow{kitchen}{ours}{\shortstack{\textbf{\method}\\\textbf{(Ours)}}} \\ \noalign{\vskip 8pt}
    \hqcap{A baker with rolled-up sleeves, a white apron, and a flour-dusted beard works in a small artisan bakery with a large brick oven. \textbf{(1)}~Before dawn he shapes and scores loaves, bakes them, and flips the door sign to open. \textbf{(2)}~In the morning an elderly woman in a green wool coat buys a round loaf and waves goodbye. \textbf{(3)}~He kneads fresh dough, braids it into loaves, glazes them with egg, and sprinkles sesame seeds. \textbf{(4)}~He slides the braids into the oven, sets a timer, and drinks a cup of coffee. \textbf{(5)}~The timer rings, and he takes out the golden braids and tastes one.} \\ \noalign{\vskip 3pt}
    \hqrow{bakery}{mosaichunk}{MosaiChunk} \\
    \hqrow{bakery}{raven}{RAVEN} \\
    \hqrow{bakery}{ours}{\shortstack{\textbf{\method}\\\textbf{(Ours)}}}
  \end{tabular}
  \caption{\hqcolor \textbf{60\,s videos generated with MiniMax-H3} (continued).}
\end{figure*}

\begin{figure}[t]
  \centering
  \includegraphics[width=\linewidth]{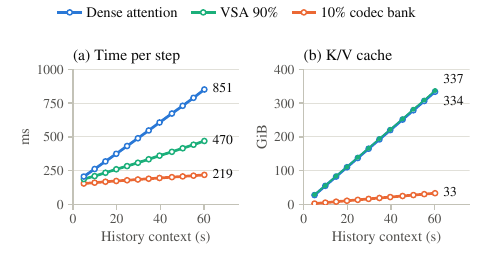}
  \caption{\textbf{Inference cost of causal MiniMax-H3 (33B) as the history grows} (4$\times$GB300).
    (a)~Time per denoising step of a 0.71\,s chunk; (b)~K/V cache held. Dense attention and VSA (90\% sparsity) keep
    every history token. Codec memory is simulated by dense attention over 10\% of the history tokens, without the cost of codec selection. At 60\,s it is
    3.9$\times$ faster than dense attention and 2.1$\times$ faster than VSA, with a 10$\times$ smaller cache.}
  \label{fig:efficiency}
\end{figure}

\paragraph[Qualitative results]{Qualitative results.}
\cref{fig:supp_retrieval,fig:supp_recon} show three more held-out examples of the retrieval and reconstruction tasks. In retrieval, \method reproduces the watermarked segment as dense attention does, even when the segment ended 41\,s before generation. In reconstruction, it keeps the scene structure that several baselines distort or lose. The videos of the supplementary material show these examples, together with further examples of retrieval, tracking, reconstruction and in-context learning.

\paragraph[Ablation of target-aware pruning]{Ablation of target-aware pruning.}
The reconstruction model uses target-aware pruning: it keeps the context windows whose camera views overlap with the target view, so it needs the target pose. \cref{tab:camera_retrieval} compares it with target-agnostic pruning: in time order, we keep a window only if its camera differs from that of every window kept so far by more than 0.25\,m in position or $45^\circ$ in viewing direction. Windows that repeat a view get no tubelets, and the others share the same 12.5\% token budget equally.

\paragraph[Adaptive token use]{Adaptive token use.}
The budget is a cap rather than a fixed cost: the PSNR gate stops selection early once a window is predicted well, so the number of tokens follows the content.
\cref{fig:adaptivity} shows this with the cap removed: the codec spends few tokens on near-static windows and many more on fast-changing ones.

\paragraph[VBench-Long scores]{VBench-Long scores.}
\cref{tab:t2v_long} gives the scores that are plotted in \cref{fig:t2v_long}.
\method is above the no-codec twin on temporal quality, visual quality and subject consistency in every segment, and slightly lower on text alignment.

\providecommand{\judgename}{Gemini}%
\paragraph[Inference cost]{Inference cost.}
\Cref{fig:efficiency} times one denoising step of a causal MiniMax-H3 (33B) model on random inputs, as its history grows to 60\,s.
This measures the cost of longer histories; the model that we train has a 15\,s memory.
With dense attention, the time per step grows linearly with the history, to 851\,ms, and the cache reaches 334\,GiB.
VSA~\cite{zhang2025vsa} is 1.8$\times$ faster but keeps the same cache.
Codec memory at a 10\% budget takes 219\,ms with a cache of 33\,GiB; this is an upper bound, since the quality gate can stop selection below the budget.

\paragraph[Long video generation]{Long video generation.}
We distill the pre-trained MiniMax-H3 with causal PDD~\cite{shaul2026pdd} and codec memory.
The model is trained on 15\,s videos and has a 15\,s memory; we extrapolate it to 60\,s videos with audio and compare it with RAVEN~\cite{lu2026raven} and MosaiChunk~\cite{zhang2026mosaichunk}.
\cref{fig:supp_h3} compares frames of five such videos.
Minute-long generation has no reference video to compare against, so we evaluate it with a vision-language model (VLM) judge, \judgename{}, on 64 prompts.
Each prompt is a sequence of five captions that describe the picture, the scripted English dialogue, and the sound and music; 46 prompts contain dialogue and 18 contain no speech.
Every method generates each prompt once.
The judge transcribes the audio track alone, and a scripted line counts as heard when the transcript matches it with a string similarity of at least 0.7.
It then scores the video without sound against the timed captions, and we average two calls per video.

\cref{tab:vlm} tabulates the results. With \method, 96\% of the scripted lines are heard, against 25--31\% with the baselines.
\method also follows the captions better, drifts less, and moves more naturally, at a similar visual quality.
Two weaknesses remain.
\method repeats itself more often than the baselines, which, however, produce less than half as much audio.
On the 18 prompts without dialogue, it occasionally invents speech, 1.9\,s per video on average and almost all of it in a single prompt, where the baselines produce none.

\section{Limitations}
\label{sec:suppl:limitations}

Codec memory is still redundant.
The codec predicts each window only from its reconstruction of the frame before it, so it removes redundancy between neighboring windows but not over the long term.
Content that leaves the view and returns is stored again.
Moving back and forth over the same content many times is therefore a clear failure case, because the budget is spent repeatedly on content that the memory already holds.
The tubelet selection is also not optimal.
It is greedy and driven by pixel error, and it does not depend on the task, so it cannot favor the regions that the model will need later.
We leave long-term redundancy removal and task-aware selection to future work.

\end{document}